\documentclass{article}
\usepackage[utf8]{inputenc}
\usepackage[T1]{fontenc}
\usepackage{lmodern}
\usepackage{geometry}
\usepackage{translator}
\usepackage[catalan, spanish, british]{babel}
\usepackage{johd}

\usepackage{amsmath}
\usepackage{float}
\usepackage{natbib}

\usepackage{titling}
\pretitle{}
\posttitle{}
\preauthor{}
\postauthor{}
\predate{}
\postdate{}

\renewcommand{\maketitlehooka}{%
  \begin{center}%
}
\renewcommand{\maketitlehookb}{%
  \end{center}%
  \vspace{1em}%
}

\newcommand{\subtitle}[1]{%
  \gdef\@subtitle{#1}%
}
\newcommand{\printsubtitle}{%
  {\large\emph{\@subtitle}\par}%
  \vspace{0.5em}%
}

\usepackage{tikz}
\usepackage{pgfplots}
\pgfplotsset{compat=1.18}
\usetikzlibrary{plotmarks}

\usepackage[colorinlistoftodos]{todonotes}

\usepackage{hyperref}
\usepackage{soul}
\usepackage{underscore}
\usepackage{array, multirow}
\usepackage{tabularx, tabulary, longtable}
\usepackage{tipa}
\usepackage{multicol}
\usepackage{makecell}
\usepackage{booktabs}
\usepackage{enumitem}
\usepackage{ragged2e}
\usepackage{xspace}
\usepackage{setspace}
\usepackage{etoolbox}

\renewcommand{\arraystretch}{1.5}
\newcolumntype{Y}{>{\RaggedRight\arraybackslash}X}

\let\oldbibliography\thebibliography
\renewcommand{\thebibliography}[1]{%
  \oldbibliography{#1}%
  \setlength{\itemsep}{8pt}%
  \setlength{\baselineskip}{11.5pt}%
}

\newcommand{\mapu}[1]{\emph{#1}}
\newcommand{\mapuex}[1]{\footnotesize\emph{#1}}
\newcommand{\gloss}[1]{\footnotesize\textsc{\lowercase{#1}}}
\newcommand{\example}[1]{\footnotesize\textbf{E.#1}\xspace}

\usepackage{titlesec}
\titleformat{\section}
  {\normalfont\Large\bfseries}
  {\thesection}{1em}{}
\titleformat{\subsection}
  {\normalfont\large\bfseries}
  {\thesubsection}{1em}{}
\titleformat{\subsubsection}
  {\normalfont\normalsize\bfseries}
  {\thesubsubsection}{1em}{}

\hypersetup{
    colorlinks=true,
    linkcolor=blue,
    citecolor=violet,
    urlcolor=blue,
    pdftitle={Positional Distribution of Verb Roots in \mapu{Mapudüngun} Radical Concatenation},
    pdfauthor={Andrés Chandía}
}

\title{\textbf{Positional Distribution of Verb Roots in \mapu{Mapudüngun} Radical Concatenation}}
\subtitle{\Large Where Does Compounding End and Suffixation Begin?}
\author{%
Andrés Chandía\\[2pt]
\small\href{mailto:andres@chandia.net}{\texttt{andres@chandia.net}}\\[8pt]
Department of Catalan Philology and General Linguistics\\ 
University of Barcelona\\[4pt]
PhD programme: Cognitive Science and Language\\[12pt]
{\small Supervised by}\\
{\small Dr. Elisabet Comelles \href{mailto:elicomelles@ub.edu}{\texttt{(elicomelles@ub.edu)}} and\\
{\small Dr. Irene Castellón \href{mailto:icastellon@ub.edu}{\texttt{(icastellon@ub.edu)}}}}
}
\date{}

\begin{document}

\begin{center}
  \vspace*{2cm}
  {\Huge\bfseries Positional Distribution of Verb Roots in \mapu{Mapudüngun} Radical Concatenation\par}
  \vspace{1em}
  {\Large Where Does Compounding End and Suffixation Begin?\par}
  \vspace{2cm}
  {\large
  Andrés Chandía\\[2pt]
  \small\href{mailto:andres@chandia.net}{\texttt{andres@chandia.net}}\\[8pt]
  Department of Catalan Philology and General Linguistics\\ 
  University of Barcelona\\[4pt]
  PhD program: Cognitive Science and Language\\[12pt]
  {\small Supervised by}\\
  {\small Dr. Elisabet Comelles \href{mailto:elicomelles@ub.edu}{\texttt{(elicomelles@ub.edu)}} and\\
  {\small Dr. Irene Castellón \href{mailto:icastellon@ub.edu}{\texttt{(icastellon@ub.edu)}}}}
  }
  \vfill
\end{center}
\thispagestyle{empty}

\newpage
\begin{abstract}
\noindent This study investigates the grammatical status of a set of verb roots in \mapu{Mapudüngun}, some of which have traditionally been analysed as suffixes within the verbal complex. Building on the radical concatenation model \citep{zuniga2006}, we suggest that the verbal morphology of \mapu{Mapudüngun} may be better captured by a recursive, category-neutral compounding system in which position determines function, rather than by a fixed template of 36 suffix slots \citep{smeets2008}.

Using a corpus of \mapu{Mapudüngun} texts spanning four centuries (1606–present), comprising 358 texts and approximately 2.3 million tokens in the full multilingual corpus and 308 texts and approximately 717,000 tokens in the monolingual \mapu{Mapudüngun} corpus, we extract and manually verify the positional distribution of 30 target forms at four positions (V1, V2, V3, V4+). For each form, we distinguish between independent verb usage, compound-initial (V1) usage, and non-initial (V2/V3/V4) usage.

The results suggest a continuum from full verb to bound suffix. Towards one end, forms such as \mapu{müle}, \mapu{elu}, and \mapu{tripa} appear predominantly in the V1 position with high independent usage, which is consistent with their status as full verbs. Towards the other end, forms such as \mapu{fal}, \mapu{küle}, \mapu{le}, \mapu{kiaw}, \mapu{yaw}, and \mapu{ñma} are restricted to non-initial positions and do not occur independently, which is consistent with their status as bound suffixes. Between these extremes, forms such as \mapu{tu}, \mapu{ye}, and \mapu{rume} show varying degrees of independence and positional flexibility, illustrating the gradient nature of the distinction between compounding and suffixation. The case of \mapu{nge}, which appears predominantly in V2 but retains its lexical meaning `to be' and high independent usage, further illustrates the complexity of the continuum.

The findings are consistent with a challenge to the 36-slot template as a grammatical reality, suggesting instead that it is better understood as a descriptive heuristic. They support and extend \citeauthor{zuniga2006}'s radical concatenation model by providing quantitative evidence for positional distribution and by identifying a continuum of grammaticalisation from full verb to bound suffix. The methodological implications of this analysis are also discussed, particularly the shift from a grammar-based morphological analyser (\textsc{agma}) to a research-based analyser (\textsc{düngupeyüm}) that adopts a lexical-based tagging approach.
\end{abstract}

\noindent\textbf{Keywords:} Mapudüngun, radical concatenation, verbal morphology, compounding, suffixation, grammaticalisation, corpus linguistics, morphological analysis

\selectlanguage{spanish}
\begin{abstract}
\noindent Este estudio investiga el estatus gramatical de un conjunto de raíces verbales en \mapu{mapudüngun}, algunas de las cuales han sido tradicionalmente analizadas como sufijos dentro del complejo verbal. Partiendo del modelo de concatenación radical \citep{zuniga2006}, sugerimos que la morfología verbal del \mapu{mapudüngun} podría describirse mejor mediante un sistema recursivo de composición neutral en cuanto a categoría, en el que la posición determina la función, en lugar de mediante una plantilla fija de 36 casillas de sufijos \citep{smeets2008}.

A partir de un corpus de textos en \mapu{mapudüngun} que abarca cuatro siglos (1606–presente), compuesto por 358 textos y aproximadamente 2,3 millones de tokens en el corpus multilingüe completo, y 308 textos y aproximadamente 717.000 tokens en el corpus monolingüe en \mapu{mapudüngun}, extraemos y verificamos manualmente la distribución posicional de 30 formas meta en cuatro posiciones (V1, V2, V3, V4+). Para cada forma, distinguimos entre uso como verbo independiente, uso como primer elemento de compuesto (V1) y uso en posición no inicial (V2/V3/V4).

Los resultados sugieren un continuo desde verbo pleno hasta sufijo ligado. Hacia un extremo, formas como \mapu{müle}, \mapu{elu} y \mapu{tripa} aparecen predominantemente en posición V1 con un alto uso independiente, lo cual es consistente con su estatus como verbos plenos. Hacia el otro extremo, formas como \mapu{fal}, \mapu{küle}, \mapu{le}, \mapu{kiaw}, \mapu{yaw} y \mapu{ñma} están restringidas a posiciones no iniciales y no aparecen de forma independiente, lo cual es consistente con su estatus como sufijos ligados. Entre ambos extremos, formas como \mapu{tu}, \mapu{ye} y \mapu{rume} muestran distintos grados de independencia y flexibilidad posicional, lo que ilustra la naturaleza gradual de la distinción entre composición y sufijación. El caso de \mapu{nge}, que aparece predominantemente en V2 pero conserva su significado léxico `ser' y un alto uso independiente, ilustra aún más la complejidad del continuo.

Los hallazgos son consistentes con una impugnación de la plantilla de 36 casillas como realidad gramatical, y sugieren que esta se entiende mejor como una heurística descriptiva. Asimismo, apoyan y amplían el modelo de concatenación radical de \citeauthor{zuniga2006}, al proporcionar evidencia cuantitativa sobre la distribución posicional y al identificar un continuo de gramaticalización desde verbo pleno hasta sufijo ligado. También se discuten las implicaciones metodológicas de este análisis, en particular el paso de un analizador morfológico basado en la gramática (\textsc{agma}) a un analizador basado en la investigación (\textsc{düngupeyüm}) que adopta un enfoque de etiquetado léxico.
\end{abstract}

\noindent\textbf{Palabras clave:} mapudüngun, concatenación radical, morfología verbal, composición, sufijación, gramaticalización, lingüística de corpus, análisis morfológico

\selectlanguage{catalan}
\begin{abstract}
\noindent Aquest estudi investiga l'estatus gramatical d'un conjunt d'arrels verbals en \mapu{mapudüngun}, algunes de les quals han estat tradicionalment analitzades com a sufixos dins del complex verbal. Partint del model de concatenació radical \citep{zuniga2006}, suggerim que la morfologia verbal del \mapu{mapudüngun} podria descriure's millor mitjançant un sistema recursiu de composició neutral quant a categoria, en què la posició determina la funció, en lloc de mitjançant una plantilla fixa de 36 caselles de sufixos \citep{smeets2008}.

A partir d'un corpus de textos en \mapu{mapudüngun} que abasta quatre segles (1606–present), compost per 358 textos i aproximadament 2,3 milions de tokens en el corpus multilingüe complet, i 308 textos i aproximadament 717.000 tokens en el corpus monolingüe en \mapu{mapudüngun}, extraiem i verifiquem manualment la distribució posicional de 30 formes objectiu en quatre posicions (V1, V2, V3, V4+). Per a cada forma, distingim entre ús com a verb independent, ús com a primer element de compost (V1) i ús en posició no inicial (V2/V3/V4).

Els resultats suggereixen un continu des de verb ple fins a sufix lligat. Cap a un extrem, formes com \mapu{müle}, \mapu{elu} i \mapu{tripa} apareixen predominantment en posició V1 amb un alt ús independent, la qual cosa és consistent amb el seu estatus com a verbs plens. Cap a l'altre extrem, formes com \mapu{fal}, \mapu{küle}, \mapu{le}, \mapu{kiaw}, \mapu{yaw} i \mapu{ñma} estan restringides a posicions no inicials i no apareixen de forma independent, la qual cosa és consistent amb el seu estatus com a sufixos lligats. Entre tots dos extrems, formes com \mapu{tu}, \mapu{ye} i \mapu{rume} mostren graus diversos d'independència i flexibilitat posicional, cosa que il·lustra la naturalesa gradual de la distinció entre composició i sufixació. El cas de \mapu{nge}, que apareix predominantment en V2 però conserva el seu significat lèxic `ésser' i un alt ús independent, il·lustra encara més la complexitat del continu.

Les troballes són consistents amb una impugnació de la plantilla de 36 caselles com a realitat gramatical, i suggereixen que aquesta s'entén millor com una heurística descriptiva. Així mateix, donen suport i amplien el model de concatenació radical de \citeauthor{zuniga2006}, en proporcionar evidència quantitativa sobre la distribució posicional i en identificar un continu de gramaticalització des de verb ple fins a sufix lligat. També es discuteixen les implicacions metodològiques d'aquesta anàlisi, en particular el pas d'un analitzador morfològic basat en la gramàtica (\textsc{agma}) a un analitzador basat en la recerca (\textsc{düngupeyüm}) que adopta un enfocament d'etiquetatge lèxic.
\end{abstract}

\noindent\textbf{Paraules clau:} mapudüngun, concatenació radical, morfologia verbal, composició, sufixació, gramaticalització, lingüística de corpus, anàlisi morfològica

\newpage
\selectlanguage{british}

\tableofcontents

\newpage
\begin{center} \begin{minipage}{14cm}
\footnotesize \textbf{Note on the spelling of \mapu{Mapuche} names}: In this article, we spell \mapu{Mapuche} names and surnames according to the \textit{Alfabeto Mapuche Unificado} (AMU), as an act of recognition and respect towards the \mapu{Mapuche} people and their language. For example, we use the forms \mapu{Longkon} and \mapu{Koña} instead of the standard bibliographical Castilianisations (Loncón, Coña). In the bibliographic references, however, the standardised forms are added in parentheses to facilitate the location of the sources.
\normalsize
\end{minipage}\end{center}

\section{\label{sec.01} Introduction}
This section introduces the research problem, situates it within the existing literature, and outlines the study's objectives, methodology, and contributions. It begins by presenting the two competing models of \mapu{Mapudüngun} verbal morphology — \cite{smeets2008}'s 36-slot template and \cite{zuniga2006}'s radical concatenation — and identifies the unresolved question that motivates this study: where does compounding end and suffixation begin? The research questions, methodology, key findings, and article structure are then presented.

\subsection{\label{sec.01.1} Background}

\mapu{Mapudüngun} (also known as \mapu{Mapuche}) is a polysynthetic language spoken in Chile and Argentina. Its verbal morphology has been the subject of extensive description, most notably in the comprehensive grammar of \cite{smeets2008}, which proposes a 36-slot template for verbal suffixes. According to this model, the verbal complex is a linear sequence of up to 36 slots, which are filled by approximately 100 suffixes. Some suffixes occupy fixed positions, while others are mobile and may appear in different slots depending on factors such as the number of derivational suffixes present (\citealp{smeets2008}: 275). Additionally, certain slots host multiple suffixes that are mutually exclusive, meaning that the template describes possible positions rather than a fully filled sequence.

An alternative view is proposed by \cite{zuniga2006}, who argues that \mapu{Mapudüngun} verbal complexes are formed through \textbf{radical concatenation} — a recursive, category-neutral compounding process in which verb roots (and occasionally nouns, adjectives, and adverbs) combine to form complex predicates. In this model, position within the verbal complex correlates with function: V1 for modifiers, V2 for the main predicate, and V3 for directional satellites.

\paragraph{\example{1} \label{e1}} 
\mapuex{ karü \hspace{8pt} -nge \hspace{10pt} -y \hspace{10pt} -ø} \hfill (\citealp{smeets2008}: 124; 14)
\begin{enumerate}[label=\alph*.]
\vspace{-10pt}
\item \label{e1a} \gloss{green +VERB +IND +3}\footnote{See the list of tags with their meanings in Section \ref{sec.07.1}.}
\item \label{e1b} \gloss{green +be \hspace{6pt} +IND +3}
\item[] `it is green'
\end{enumerate}
\normalsize

Consider \hyperref[e1]{E.1}. In \cite{smeets2008}'s template, \mapu{-nge-} is analysed as a verbaliser suffix (slot 36) that turns the adjective \mapu{karü} `green' into a verb (gloss \hyperref[e1a]{a}). In \cite{zuniga2006}'s radical concatenation, \mapu{nge} is simply the verb root `to be' combining with the adjective root \mapu{karü} in a compound (gloss \hyperref[e1b]{b}). The surface form is identical; the analysis differs.

This single example encapsulates the central problem addressed in this study: when the same surface form admits two radically different analyses, how do we determine which one is correct? The following section develops this question.

\subsection{\label{sec.01.2} The Problem: Where Does Compounding End and Suffixation Begin?}

Despite the descriptive power of both models, a fundamental question remains unresolved. \cite{smeets2008}'s 36-slot template treats many forms as \textbf{suffixes} — bound morphemes that occupy fixed positions and have grammatical functions. \cite{zuniga2006}'s radical concatenation treats some of these forms as \textbf{verb roots} that can, in principle, occupy any position in a compound.

Consider the form \mapu{nge} in \hyperref[e1]{E.1}. Under \cite{smeets2008}' analysis, it is a verbaliser suffix (slot 36); under \cite{zuniga2006}'s, it is the verb root `to be' in a compound. The surface form is identical, but the two analyses make different predictions: if \mapu{nge} is a suffix, it should be restricted to a fixed position and should not appear independently; if it is a verb root, it should be able to appear in multiple positions and retain lexical meaning. Testing these predictions requires systematic positional data — which, to date, has not been available.

The distinction is not merely terminological. It has implications for:

\begin{itemize}
    \item How we understand \mapu{Mapudüngun} morphological typology
    \item How we analyse and segment verbal forms
    \item How we model grammaticalisation processes
\end{itemize}

This study aims to fill this gap by providing quantitative evidence on the positional distribution of 30 target forms across a four-century corpus.

\subsection{\label{sec.01.3} Research Questions}

This study addresses the following research questions:

\begin{enumerate}
    \item \textbf{What is the positional distribution of forms traditionally analysed as suffixes?} Do they appear in V1 position, or are they restricted to non-initial positions (V2, V3, V4+)?
    \item \textbf{What distinguishes compounding from suffixation?} Is it a categorical distinction, or a continuum?
    \item \textbf{What might positional distribution reveal about grammaticalisation in \mapu{Mapudüngun}?} Are there diachronic patterns in the loss of V1 position?
\end{enumerate}

\subsection{\label{sec.01.4} Methodology Overview}

To answer these questions, we compiled a corpus of \mapu{Mapudüngun} texts spanning four centuries (1606–present), including sources from \cite{febres1765}, \cite{deaugusta1903}, \cite{mosbach1930}, \cite{smeets2008}, and contemporary narratives, among others (see §\ref{sec.07.4} for a complete list).

A crucial distinction for this study is that between \textbf{stem-level suffixation} (non-fixed, derivational) and \textbf{inflectional suffixation} (fixed TAM\footnote{\textbf{TAM} stands for Tense, Aspect, and Mood — the three grammatical categories typically marked on verbs.}, person, number). While inflectional suffixes occupy fixed positions and are uncontroversially suffixes, this study focuses on the former: forms traditionally treated as stem-level suffixes that may be better analysed as verb roots participating in radical concatenation.

We extracted occurrences of 30 target base forms (with their phonological variants, yielding 53 distinct surface forms in the automatic extraction). The criteria for their selection are described in §\ref{sec.03.2}.

\begin{itemize}
    \item Forms traditionally analysed as suffixes (\mapu{fal, küle, le, kiaw, yaw, ñma})
    \item Forms with homophonous suffix counterparts (\mapu{müle/küle/le, nie/nie} suffixes, \mapu{nge/nge} suffixes)
    \item Forms that participate in compounds but have been claimed to occupy specific positions (\mapu{kintu, kon, tripa})
\end{itemize}

For each form, we recorded its position in the verbal complex (V1, V2, V3, V4+) and distinguished between independent verb usage, compound-initial (V1) usage, and non-initial (V2/V3/V4) usage. Manual verification was conducted on a sample of up to 60 random occurrences per form (some forms yielded fewer; see §\ref{sec.03.4}) to ensure accuracy and filter out noise (e.g., dictionary entries, OCR errors, Spanish loanwords).

The corpus is described in quantitative detail in §\ref{sec.03.1}: number of texts, tokens, forms, and occurrences by period.

\subsection{\label{sec.01.5} Key Findings}

The results suggest a \textbf{continuum} from full verb to bound suffix. Note that the results below are based on manual verification of a sample of occurrences per form (see §\ref{sec.03.4}); the full quantitative data are presented in §\ref{sec.04}.

\begin{itemize}
    \item \textbf{Full verbs} such as \mapu{müle, tripa, nge}, and \mapu{elu} appear predominantly in V1 position with high independent usage, consistent with their status as verbs.
    \item \textbf{Verb roots} such as \mapu{fem, nü, kintu, ye, el}, and \mapu{pe} show strong V1 preference with significant independent usage, which appear to function as roots participating freely in compounds.
    \item \textbf{Verb roots with V2 preference} such as \mapu{pu, tu}, and \mapu{kantu} appear predominantly as heads of compounds.
    \item \textbf{Bound suffixes} such as \mapu{fal, küle, le, kiaw, yaw}, and \mapu{ñma} appear to be restricted to non-initial positions and do not occur independently in the corpus.
\end{itemize}

These findings are consistent with a challenge to the 36-slot template as a grammatical reality and support a model in which \mapu{Mapudüngun} verbal complexes are formed through recursive radical concatenation. Position correlates with function: V1 for lexical modifiers, V2 for heads, and V3/V4 for grammatical markers. The distinction between compounding and suffixation appears to be a matter of degree rather than category, with grammaticalisation operating as a continuum.

\subsection{\label{sec.01.6} Contribution and Implications}

This study makes several contributions:

\begin{enumerate}
    \item \textbf{Empirical}: Offers quantitative positional data for 30 forms, based on manual verification.
    \item \textbf{Theoretical}: May refine the radical concatenation model and challenges the 36-slot template.
    \item \textbf{Methodological}: Suggests the diagnostic value of V1 position for distinguishing compounding from suffixation.
    \item \textbf{Practical}: Offers criteria for morphological analysis and automatic segmentation.
\end{enumerate}

The findings have implications for the typology of polysynthetic languages, the analysis of compounding vs. suffixation, and the study of grammaticalisation.

\subsection{\label{sec.01.7} Article Structure}

This article is organized as follows. Section \ref{sec.02} reviews the theoretical background, contrasting \cite{smeets2008}'s 36-slot template with \cite{zuniga2006}'s radical concatenation. Section \ref{sec.03} describes the methodology, including the corpus, target forms, extraction procedure, and manual verification. Section \ref{sec.04} presents the results, including positional distribution, independent vs. compound usage, phonological conditioning, and the compound inventory. Section \ref{sec.05} discusses the theoretical implications, including position-function correlation, grammaticalisation as a continuum, and the revisited 36-slot template. Section \ref{sec.06} concludes with a summary of the findings and directions for future research.

\section{\label{sec.02} Theoretical Background}

This section presents the two competing models of \mapu{Mapudüngun} verbal morphology that form the theoretical backdrop of this study. It begins by describing \cite{smeets2008}'s 36-slot template, including its structure, the distinction between fixed and mobile suffixes, and the assumptions underlying the suffixation analysis. It then presents \cite{zuniga2006}'s radical concatenation model, focusing on its core claims about category-neutral compounding and positional function. Finally, it identifies the unresolved question that motivates this study: what distinguishes compounding from suffixation, and what diagnostic criteria can be used to differentiate them?

\subsection{\label{sec.02.1} Smeets' 36-Slot Template}

One of the most comprehensive description of \mapu{Mapudüngun} verbal morphology to date is \citeauthor{smeets2008}' grammar, which proposes a template of 36 slots for verbal suffixes. In this model, the verbal complex is analysed as a linear sequence of positions, each of which can be filled by a specific suffix or set of suffixes. The template distinguishes between:

\begin{itemize}
    \item \textbf{Inflectional suffixes} (slots 1–15): These occupy fixed positions and mark grammatical categories such as tense, mood, and person.
    \item \textbf{Derivational suffixes} (slots 16–36): These are further subdivided into fixed and mobile suffixes. Some derivational suffixes have fixed positions, while others can appear in different slots depending on factors such as the number of suffixes present (\citealp{smeets2008}: 275).
\end{itemize}

The mobility of certain suffixes is a key feature of \citeauthor{smeets2008}' model. As she states, \textit{``The mobility of some verbal suffixes does not fail to affect the validity of the system of assigning each suffix to a slot. The slot system is more rigid than can be accounted for by the data''} (\citealp{smeets2008}: 177). She further notes that \textit{``the more suffixes there are, the less mobile they are''} (\citealp{smeets2008}: 275), suggesting that positional flexibility is constrained by the overall complexity of the verbal form.

\citeauthor{smeets2008} acknowledges that several of the suffixes she describes are historically derived from verb roots. For example, she notes that the aspectual suffixes \mapu{-nie-, -künu-, -meke-}, and \mapu{-(kü)le-} parallel the verb stems \mapu{nie-} `to have', \mapu{künu-} `to let be', \mapu{meke-} `to be busy', and \mapu{müle-} `to be' respectively (\citealp{smeets2008}: 173). She also recognises that some verbal forms are formed through composition and concatenation, and that certain suffixes are ``relics of verb compounding processes which have developed into productive systems of suffixation'' (\citealp{smeets2008}: 317–318). However, her treatment of these forms remains within the slot-based framework: despite acknowledging their origin as verb roots, she analyses them as suffixes on the basis of their position, meaning, and distribution, arguing that they have undergone grammaticalisation from verbs to bound morphemes. This approach, while descriptively useful, may consider as suffixes forms that, under the analysis proposed here, are better understood as verb roots participating in compounds.

Despite its descriptive power, the 36-slot template raises a fundamental question: if many of these forms are historically derived from verb roots, and if some of them retain lexical meaning, at what point does a verb root become a suffix? This question is at the heart of the present study.

Two verbs derived from the adjective \mapu{kim} illustrate the template of a complex verbal form analysed under \citeauthor{smeets2008}' terms (glosses are reproduced from her analyses):

\paragraph{\example{2} \label{e2}}~
\vspace{-10pt}\begin{enumerate}[label=\alph*.]
\item \label{e2a} \mapuex{ kim \hspace{37pt} -el  \hspace{15pt} -tu \hspace{12pt} -che \hspace{18pt} -ke \hspace{13pt} -fu \hspace{12pt} -y \hspace{12pt} -ø} \hfill (\citealp{smeets2008}: 456; 8)\\
      \gloss{learn/know +CA\textsuperscript{34} +TR\textsuperscript{33} +person +CF\textsuperscript{14} +IPD\textsuperscript{8} +IND\textsuperscript{4} +3\textsuperscript{3}}\\
      `he used to teach people'
\item \label{e2b} \mapuex{ kim \hspace{37pt} -el \hspace{15pt} -tu \hspace{12pt} -nie \hspace{18pt} -fu \hspace{12pt} -y \hspace{14pt} -ø} \hfill (\citealp{smeets2008}: 458; 27)\\
      \gloss{learn/know +CA\textsuperscript{34} +TR\textsuperscript{33} +PRPS\textsuperscript{32} +IPD\textsuperscript{8} +IND\textsuperscript{4} +3\textsuperscript{3}}\\
      `he was still teaching'
\end{enumerate}
\normalsize

The glosses in \hyperref[e2]{E.2} include the slot numbers (numbers in superscript) assigned by \citeauthor{smeets2008} to the corresponding suffixes. Following \cite{chandia2025}, the root \mapu{kim} is analysed as an adjective meaning `wise, knower'; thus, in these examples it would constitute a verbalised adjective rather than a verbal root, as \citeauthor{smeets2008}' analysis assumes.

Several alternative analyses may be proposed here. First, the morpheme \mapu{-el}, recognised by \citeauthor{smeets2008} as a causative allomorph of \mapu{-ül}, may be better understood as the verb \mapu{el} `to leave (in a certain manner)' forming a compound via adjective incorporation: \mapu{kim} `wise' + \mapu{el} `to leave' → `to leave (someone) wise', i.e. `to teach'. Alternatively, \mapu{-el} could be an allomorph of \mapu{elu} `to give', yielding `to give knowledge'. Second, in \hyperref[e2a]{E.2a}, the noun incorporation \mapu{che} `person' further supports the radical concatenation approach: the compound is \mapu{kim-el-tu-che}, literally `to leave-wise-APPL-person'. Third, \mapu{nie} in \hyperref[e2b]{E.2b}, analysed by \citeauthor{smeets2008} as the progressive persistent suffix, may instead be the verb \mapu{nie} `to have'; while this reading is difficult to render in English or Spanish, this may reflect a typological mismatch rather than an inconsistency in \mapu{Mapudüngun}. Fourth, the suffix \mapu{tu}, tagged as a transitiviser by \citeauthor{smeets2008}, may be preferably analysed as an applicative (\citealp{zuniga2006}: 123; see also \citealp{chandia2026b}: §3.7–§3.8, or the extended preprint version \citealp{chandia2026a}). Finally, \mapu{-fu}, classified as `impeditive' by \citeauthor{smeets2008}, has been reanalysed as a `ruptured implicature' marker \citep{golluscio2000}, an `antiperfect' \citep{soto-hasler2015}, and more recently as a `frustrative' \citep{fuentes2023}.

\subsection{\label{sec.02.2} Zúñiga's Radical Concatenation}

An alternative model has been proposed by \cite{zuniga2006}, who argues that \mapu{Mapudüngun} verbal complexes are formed through \textbf{radical concatenation} — a recursive, category-neutral compounding process. In this model, verb roots (and occasionally nouns, adjectives, and adverbs) combine to form complex predicates. \citeauthor{zuniga2006} identifies at least three positions within the verbal complex:

\begin{itemize}
    \item \textbf{V1}: A set of roots that function as modifiers, including modal elements (\mapu{kim-} `to know', \mapu{küpa-} `to come/want'), aspectual elements (\mapu{ina-} `back', \mapu{wüño-} `re-'), and others.
    \item \textbf{V2}: An open class of verb roots that serve as the main predicate.
    \item \textbf{V3}: A set of directional roots (\mapu{kon-} `enter', \mapu{tripa-} `exit', \mapu{tüku-} `put', \mapu{(n)entu-} `take out') that specify the direction or path of the action.
\end{itemize}

Crucially, in \citeauthor{zuniga2006}'s model, these positions are not fixed slots but rather functional positions within a compound. The same root can, in principle, appear in different positions depending on its function in the compound. This stands in contrast to \citeauthor{smeets2008}' template, which assigns each suffix to a specific slot.

\citeauthor{zuniga2006}'s model has the advantage of capturing the recursive nature of \mapu{Mapudüngun} verbal morphology. Compounds can be extended by adding more roots, and the resulting structure is not a linear sequence of slots but a hierarchical combination of elements. However, \citeauthor{zuniga2006} does not provide quantitative data on the positional distribution of these roots, nor does he systematically address the question of where compounding ends and suffixation begins.

This recursive structure appears consistent with \cite{baker1988}'s theory of incorporation, which treats noun and verb incorporation as a unified syntactic process. In \citeauthor{baker1988}'s framework, incorporated elements are not simple affixes but full lexical roots that combine with a verbal head, a model that aligns with the radical concatenation observed in \mapu{Mapudüngun}.

To illustrate \citeauthor{zuniga2006}'s description of radical concatenation, we present three of his examples in \hyperref[e3]{E.3}:

\paragraph{\example{3} \label{e3}}~
\vspace{-10pt}
\begin{enumerate}[label=\alph*.]
\item \label{e3a} \mapuex{ adkintu \hspace{20pt} -we  \hspace{29pt} -ngillan -mansun \hspace{8pt} -kiyaw \hspace{16pt} -i } \hfill (\citealp{zuniga2006}: 181; 94.C2)\\
      \gloss{look.after +recently +bought +ox +ambulative +IND}\\
      `anda cuidando bueyes recién comprados' \\
      `he's looking after some newly purchased oxen'
\item \label{e3b} \mapuex{ pepi \hspace{2pt} -ütrüf \hspace{4pt} -püra \hspace{1pt} -m \hspace{6pt} -la \hspace{10pt} -y} \hfill (\citealp{zuniga2006}: 181; 93)\\
      \gloss{can +throw +up +CA +NEG +IND}\\
      `no pudo arrojar la piedra hacia arriba' \\
      `he couldn't throw the stone upwards'
\item \label{e3c} \mapuex{ kim \hspace{10pt} -wingkadungu \hspace{10pt} -ke \hspace{8pt} -n} \hfill (\citealp{zuniga2006}: 179; 91)\\
      \gloss{know +speak.Spanish +HAB +IND.1SG}\\
      `sé hablar castellano' \\
      `I can speak Spanish'
\end{enumerate}
\normalsize

As \citeauthor{zuniga2006} (\citeyear{zuniga2006}: 181) points out, a verbal phrase consisting of one or more verbal roots may incorporate a nominal element into the verbal complex. This nominal element may be the root of a noun (\mapu{mansun} `ox' in \hyperref[e3a]{E.3a}), a compound noun (\mapu{wingkadungu} `Spanish' < \mapu{wingka} `foreigner' + \mapu{dungu} `matter, speech' in \hyperref[e3c]{E.3c}), or a complex noun phrase.

\hyperref[e3a]{E.3a} also illustrates another feature of radical concatenation: the compound verb \mapu{adkintu} itself consists of two roots — \mapu{ad} `exterior, shape, face' and \mapu{kintu} `to look for, to search' — forming a complex predicate meaning `to look after, to watch over'. While \citeauthor{zuniga2006} treats this as a lexicalised form, its compositional nature is evident: `to look for the exterior/shape' → `to observe, to watch over'. The entire form \mapu{adkintu-we-ngillan-mansun-kiyaw-i} thus appears to contain multiple layers of concatenation: a lexicalised verb-noun compound (\mapu{adkintu}), a noun incorporation (\mapu{we-ngillan-mansun} `recently-bought ox'), and a directional suffix (\mapu{-kiyaw} `ambulative').

\hyperref[e3b]{E.3b} illustrates the recursive nature of radical concatenation: three verb roots (\mapu{pepi} `can', \mapu{ütrüf} `throw', \mapu{püra} `up') combine to form a complex predicate, with the causative suffix \mapu{-m} and negation \mapu{-la} attached to the resulting stem. Finally, \hyperref[e3c]{E.3c} shows the incorporation of a compound noun (\mapu{wingkadungu} `Spanish') into a verbal complex headed by \mapu{kim} `to know', with the habitual suffix \mapu{-ke} and 1st person inflection.

\subsection{\label{sec.02.3} The Problem: Compounding vs. Suffixation}

The tension between these two models centres on a single question: \textbf{what distinguishes a verb root in a compound from a suffix?}

This question is part of a broader challenge in morphological theory: the distinction between compounding and suffixation is not always clear-cut. As \cite{haspelmath2011b} notes, word segmentation is inherently indeterminate in many languages, and the boundary between roots, clitics, and affixes is often gradient rather than categorical. \cite{haspelmath2025} further argues that compound and incorporation constructions are best understood as combinations of adjacent roots, which aligns with the radical concatenation model proposed for \mapu{Mapudüngun}.

\begin{table}[H]
\centering
\caption{Competing criteria for distinguishing compounds from suffixes}
\label{tab:01}
\begin{tabular}{p{0.14\linewidth} p{0.32\linewidth} p{0.30\linewidth}}
\toprule
\textbf{Model} & \textbf{Diagnostic criterion} & \textbf{Implication for analysis} \\
\midrule
\cite{smeets2008} & Position in the 36-slot template & Suffixes occupy fixed or semi-fixed slots; their position is grammatically determined \\
\cite{zuniga2006} & Position in the verbal compound & Roots can appear in any position (V1, V2, V3); position reflects function, not category \\
\bottomrule
\end{tabular}
\end{table}

\paragraph{\example{4} \label{e4}}~
\vspace{-10pt}
\begin{enumerate}[label=\alph*.]
\item \label{e4a} \mapuex{ tu \hspace{12pt} -a \hspace{12pt} -y \hspace{8pt} -m \hspace{2pt} -i} \hfill (\citealp{devaldivia1684})\\
      \gloss{take +FUT +IND +2 +SG}\\
      `you will take'
\item \label{e4b} \mapuex{ tu \hspace{12pt} -nie \hspace{8pt} -n} \hfill (Corpus data)\\
      \gloss{take +have +INF}\\
      `to have taken'
\item \label{e4c} \mapuex{ laku \hspace{64pt} -tu \hspace{14pt} -a \hspace{12pt} -fi \hspace{6pt} -el} \hfill (\citealp{mosbach1930})\\
      \gloss{grand(father/son) +take +FUT +3P +OVN}\\
      `to take him [as] grand(father/son)'
\item \label{e4d} \mapuex{ lawen \hspace{16pt} -tu \hspace{14pt} -n} \hfill (Corpus data)\\
      \gloss{medicine +take +INF}\\
      `to medicate'
\item \label{e4e} \mapuex{ tripa \hspace{6pt} -tu \hspace{5pt} -y} \hfill (Corpus data)\\
      \gloss{leave +RE +3}\\
      `she went out again'
\end{enumerate}
\normalsize

In \hyperref[e4]{E.4}, the form \mapu{tu} appears in five distinct functions across different positions within the verbal complex: as an independent verb (`to take') in \hyperref[e4a]{E.4a}; as a compound modifier in V1 (\mapu{tu-nie-n} `to have taken') in \hyperref[e4b]{E.4b}; as a compound head in V2 (\mapu{laku-tu-a-fi-el} `to take him as grandson') in \hyperref[e4c]{E.4c}; as a denominal verbaliser in V2 (\mapu{lawen-tu-n} `to medicate', literally `to take medicine') in \hyperref[e4d]{E.4d}; and as a repetitive marker in V3 (\mapu{tripa-tu-y} `she went out again') in \hyperref[e4e]{E.4e}.

Crucially, \citeauthor{smeets2008} does not recognise these as the same suffix appearing in different positions. Instead, she assigns them to three different slots based on their function: slot 36 (verbaliser), slot 33 (transitiviser), and slot 16 (repetitive/restorative)\footnote{The slot numbers refer to \cite{smeets2008}'s 36-slot template.}. This multiplication of categories appears to be a direct consequence of the slot-based template: when the same form appears in different positions with different functions, the template forces a proliferation of homophonous suffixes.

In the radical concatenation model proposed here, no such proliferation is necessary. The form \mapu{tu} is a single verb root (`to take') whose function — lexical verb, applicative, or repetitive marker — is determined by its position in the compound. This positional flexibility — the same form \mapu{tu} appearing in V1, V2, and V3 with different functions — may challenge the slot-based analysis and supports a unified account under radical concatenation.

This study proposes that \textbf{V1 position} may serve as the primary diagnostic for distinguishing verb roots from bound suffixes. This diagnostic is motivated by several considerations. First, in compound structures, the first element typically functions as a modifier, a role that requires lexical independence — a property of verb roots, not bound suffixes. Second, \citeauthor{smeets2008} (\citeyear{smeets2008}: 173, 317) herself acknowledges that many suffixes are historically derived from verb roots and that some retain independent usage, suggesting that the distinction is one of degree rather than category. Third, \citeauthor{zuniga2006}'s radical concatenation model treats V1 as a position filled by verb roots that function as modifiers; forms that cannot appear in V1 are outside the compounding system. Finally, grammaticalisation theory (\citealp{hopper_traugott2003}; \citealp{lehmann1995}) predicts that as a form grammaticalises from verb to suffix, it loses independence, positional freedom, and lexical meaning — with loss of V1 position being a key diagnostic.

Accordingly, if a form can appear in V1 position — either as an independent verb or as the first element of a compound — it is analysed here as a verb root. If a form is restricted to non-initial positions (V2, V3, V4+) and never appears independently, it is analysed as a bound suffix. This diagnostic is tested empirically in the present study.

\subsection{\label{sec.02.4} Previous Work}

This study builds on previous research by the author. \cite{chandia2026b} (see also the extended preprint version \citealp{chandia2026a}) analysed the valency classification of \mapu{Mapudüngun} verbal roots, focusing on the causative suffixes \mapu{-(ü)m} and \mapu{-(ü)l}, the transitive suffix \mapu{-tu}, and aspectual suffixes such as \mapu{-nie} and \mapu{-künu}. The study indicated that some suffixes have homophonous verb counterparts, suggesting a continuum between compounding and suffixation.

\cite{chandia2026c} examined a set of preverbal roots (\mapu{kim, küpa, pepi, kalli, wüño, shinge}) and suggested that not all of these forms constitute a special class of auxiliaries or particles; rather, they are ordinary verb roots that participate in radical concatenation. The study identified V2 attestations for some of these roots, consistent with their status as full lexical verbs.

The present study extends this line of research by systematically analysing the positional distribution of 30 forms across the corpus, providing quantitative evidence for the continuum hypothesis.

\section{\label{sec.03} Methodology}

This section describes the corpus, the selection of target forms, the extraction and annotation procedure, and the manual verification process. The methodology is designed to test the hypothesis that positional distribution — specifically, the ability to appear in V1 position — may serve as a diagnostic for distinguishing verb roots from bound suffixes. The section begins by describing the composition and sources of the corpus, then presents the criteria for selecting the 30 target forms, followed by the extraction and tagging procedure, and concludes with the manual verification protocol used to ensure data reliability.

\subsection{\label{sec.03.1} Corpus}

The corpus used in this study comprises \mapu{Mapudüngun} texts spanning four centuries (1606–present). It includes published sources covering a range of genres: narratives, conversations, dictionaries, grammatical descriptions, and oral histories. All texts are published materials compiled by the author or accessed through the CORLEXIM database \citep{chandia2014}.

\subsubsection{\label{sec.03.1.1} Two corpora, two purposes}

Two corpora were used at different stages of the analysis:

\begin{itemize}
    \item \textbf{Full corpus (multilingual)}: the complete collection of texts compiled for this study, spanning all periods. This corpus contains material in \mapu{Mapudüngun}, Spanish, and English, as well as a small amount of Latin and HTML coding. It was used as the source for translation and contextual information during manual verification.
    \item \textbf{Monolingual \mapu{Mapudüngun} corpus}: a cleaned subset of the full corpus containing only \mapu{Mapudüngun} text (with some residual noise from the cleaning process). This corpus was used for the automated extraction and positional analysis of the 30 target forms.
\end{itemize}

For clarity, we further distinguish between four sub-corpora used at different stages of the analysis:

\begin{itemize}
    \item \textbf{Full corpus}: see above.
    \item \textbf{Monolingual corpus}: see above.
    \item \textbf{Automatic extraction corpus}: the monolingual corpus processed by the automated Python script (see §\ref{sec.03.3}).
    \item \textbf{Manual verification corpus}: the sample of up to 60 occurrences per form extracted for manual verification (see §\ref{sec.03.4}).
\end{itemize}

A complete list of all 358 texts in the full corpus and 308 texts in the monolingual corpus is provided in Appendix \ref{sec.07.4} (see also \citealp{chandia2026c}: §7.2).

\subsubsection{\label{sec.03.1.2} Periodisation}

The corpus is organized into three chronological periods, following the periodisation established in \cite{chandia2026c}:

\begin{table}[H]
\centering
\caption{Corpus Periodisation}
\label{tab:02}
\begin{tabular}{p{0.14\linewidth} p{0.14\linewidth} p{0.40\linewidth}}
\toprule
\textbf{Period} & \textbf{Time span} & \textbf{Key sources} \\
\midrule
Early Contact & 1606–1846 & de Valdivia (1606, 1684), Febrés (1765, 1846) \\
Transition & 1916–1930 & de Augusta (1916, 1934), Wilhelm et al. (1930) \\
Contemporary & 1992–present & Salas (1992), Zúñiga (2006), Smeets (2008), and contemporary narratives \\
\bottomrule
\multicolumn{3}{p{12cm}}{\footnotesize Note: Dictionaries and vocabularies by de Valdivia (1606), Febrés (1765, 1846) and de Augusta (1916) were consulted through the CORLEXIM web interface -- Corpus Lexicográfico del \mapu{Mapudüngun} \citep{chandia2014}.} \\
\end{tabular}
\end{table}
\normalsize

\subsubsection{\label{sec.03.1.3} Quantitative description}

Tables \ref{tab:03} and \ref{tab:04} provide a quantitative description of the two corpora by period. Table \ref{tab:03} reports the full multilingual corpus; Table \ref{tab:04} reports the monolingual \mapu{Mapudüngun} corpus used for positional analysis.

\begin{table}[H]
\centering
\caption{Full corpus (multilingual): quantitative description by period}
\label{tab:03}
\begin{tabular}{l c c c c}
\toprule
\textbf{Period} & \textbf{Texts} & \textbf{Tokens\textsuperscript{a}} & \textbf{Types\textsuperscript{b}} & \textbf{TTR\textsuperscript{c}} \\
\midrule
Early Contact & 9 & 299,168 & 77,609 & 0.259 \\
Transition & 11 & 761,410 & 154,255 & 0.203 \\
Contemporary & 338 & 1,258,227 & 237,721 & 0.189 \\
\midrule
\textbf{Total} & \textbf{358} & \textbf{2,318,805} & \textbf{426,832} & \textbf{0.184} \\
\bottomrule
\multicolumn{5}{p{15cm}}{\footnotesize \textsuperscript{a}~``Tokens'' = running words (whitespace-separated word forms). \textsuperscript{b}~``Types'' = distinct word forms (case-sensitive). \textsuperscript{c}~``TTR'' = type/token ratio, calculated as types ÷ tokens. The total row is not the sum of period-level types, because some types occur in more than one period.} \\
\end{tabular}
\end{table}
\normalsize

\begin{table}[H]
\centering
\caption{Monolingual \mapu{Mapudüngun} corpus: quantitative description by period}
\label{tab:04}
\begin{tabular}{l c c c c}
\toprule
\textbf{Period} & \textbf{Texts} & \textbf{Tokens} & \textbf{Types} & \textbf{TTR} \\
\midrule
Early Contact & 9 & 54,068 & 14,721 & 0.272 \\
Transition & 11 & 162,778 & 48,141 & 0.296 \\
Contemporary & 288 & 499,941 & 92,399 & 0.185 \\
\midrule
\textbf{Total} & \textbf{308} & \textbf{716,787} & \textbf{146,146} & \textbf{0.204} \\
\bottomrule
\multicolumn{5}{p{15cm}}{\footnotesize Note: The difference in the number of texts between the full corpus (358) and the monolingual corpus (308) reflects 50 Contemporary texts that contained no \mapu{Mapudüngun} material after the cleaning process and were therefore excluded from the monolingual corpus. The total row is not the sum of period-level types, because some types occur in more than one period.} \\
\end{tabular}
\end{table}
\normalsize

\subsubsection{\label{sec.03.1.4} Interpretation}

The full multilingual corpus comprises 358 texts and approximately 2.3 million tokens. The monolingual \mapu{Mapudüngun} corpus used for extraction comprises 308 texts and approximately 717,000 tokens. Other cleaned versions were produced during the development of the cleaning methodology but were not used for the final extraction. The cleaning process removed a substantial amount of non-\mapu{Mapudüngun} material, particularly in the Early Contact and Transition periods, where bilingual texts (grammars, dictionaries) dominate. As a result, the monolingual corpus represents approximately 31\% of the full corpus in terms of tokens and 34\% in terms of types. This difference reflects both the removal of non-\mapu{Mapudüngun} material and the consolidation of variant spellings during cleaning.

The type/token ratio (TTR) is highest in the Transition period in both corpora (0.296 monolingual; 0.203 full) and lowest in the Contemporary period (0.185 monolingual; 0.189 full). This is consistent with the larger size of the Contemporary corpus: as a corpus grows, more tokens are repetitions of already-seen types, reducing the TTR. The TTR should therefore not be interpreted as a measure of lexical richness across periods of different sizes, but rather as a descriptive statistic of the corpus itself.

\subsubsection{\label{sec.03.1.5} Pre-processing of the monolingual corpus}

To produce the monolingual \mapu{Mapudüngun} corpus from the full corpus, two processes were applied:

\begin{enumerate}
    \item \textbf{Cleaning}: removal of non-\mapu{Mapudüngun} material (Spanish, English, Latin, HTML coding) where possible. Some residual noise remains, as the automatic filters could not remove every non-\mapu{Mapudüngun} token (see §\ref{sec.03.3} for the filtering procedure).
    \item \textbf{Spelling normalisation}: unification of spelling following the \textit{Alfabeto Mapuche Unificado} (AMU) graphemary where possible (e.g., \mapu{huentru} → \mapu{wentru}, \mapu{mvleken} → \mapu{müleken}). Unification is not 100\% complete, and some orthographic variation remains across sources and periods.
\end{enumerate}

\subsubsection{\label{sec.03.1.6} Counting method}

Token and type counts were obtained using a Python script (see Appendix \ref{sec.07}) that processes the corpus files and computes the following measures:

\begin{itemize}
    \item \textbf{Tokens}: running words, defined as whitespace-separated sequences of characters. This is an approximation: it does not distinguish between word forms and punctuation-attached forms (e.g., \mapu{küme,} is counted as a single token).
    \item \textbf{Types}: distinct word forms, case-sensitive. Two tokens are considered the same type if they are identical character sequences.
    \item \textbf{Type/token ratio (TTR)}: the ratio of types to tokens, calculated as types ÷ tokens. A higher TTR indicates greater lexical diversity; a lower TTR indicates more repetition.
\end{itemize}

The `\mapu{Mapudüngun}-only' filter used in the cleaning process is approximate: it includes any token consisting solely of \mapu{Mapudüngun} characters (a--z, ü, ñ, and accented vowels). This may also capture some Spanish or English words (e.g., \mapu{no}, \mapu{la}, \mapu{fill}), which are indistinguishable from \mapu{Mapudüngun} forms by character set alone.

The character set used for filtering is based on the \textit{Alfabeto Mapuche Unificado} (AMU). The AMU comprises the following letters: \textit{a, ch, d, e, f, g, i, k, l, ll, m, n, ng, ñ, o, p, r, s, sh, t, tr, u, ü, w, y}\footnote{In AMU, each letter represents a distinct sound, with the exception of \mapu{ü}, which represents two allophones: [\textbari] in stressed syllables and [\textreve] in unstressed or secondary-stressed syllables. Note that some of these are digraphs (\textit{ch, ll, ng, sh, tr}), representing single phonological units.}, and does not include the letters \textit{b, c, h, j, q, v, x, z}. However, these letters do appear in other orthographic traditions for \mapu{Mapudüngun} (e.g., Castilianised spellings such as \mapu{buta} for \mapu{füta}, \mapu{lonco} for \mapu{longko}, \mapu{huentru} for \mapu{wentru}), as well as in Spanish and English loanwords. Their presence is therefore not a reliable indicator of non-\mapu{Mapudüngun} material; this is one reason why the cleaning process is approximate and why full spelling unification remains an ongoing task.

Note that the present study is based exclusively on published materials or materials accessed through the CORLEXIM database \citep{chandia2014}, which provides scholarly access to historical and contemporary \mapu{Mapudüngun} dictionaries. No fieldwork with human subjects was conducted for this study, and no personal data were collected or processed. All sources are publicly available and properly cited.

\subsection{\label{sec.03.2} Target Forms}

Thirty forms were selected for analysis based on their relevance to the suffixation debate. A form was considered relevant if it met at least one of the following criteria:

\begin{itemize}
    \item It is traditionally analysed as a suffix in \citeauthor{smeets2008}'s 36-slot template (e.g., \mapu{fal}, \mapu{küle}, \mapu{le}, \mapu{kiaw}, \mapu{yaw}, \mapu{ñma}, \mapu{ma}). Such forms provide a direct test of the suffix analysis: if they can also appear in V1 position or independently, their suffix status is questionable.
    \item It has a homophonous suffix counterpart that also occurs as an independent verb (e.g., \mapu{müle}/\mapu{küle}/\mapu{le}, \mapu{nie}/\mapu{nie} suffixes, \mapu{nge}/\mapu{nge} suffixes). Such forms allow us to compare the behaviour of the independent verb with that of the putative suffix.
    \item It participates in compounds but has been claimed to occupy a specific slot (e.g., \mapu{kintu}, \mapu{künu}, \mapu{meke}). Such forms allow us to test whether the slot-based analysis captures their positional distribution.
\end{itemize}

Throughout this article, we distinguish between \textbf{forms} (the 30 target items) and \textbf{occurrences} (individual instances of a form in the corpus). When counts are reported, we specify whether we are counting forms or occurrences.

The full list of target forms is presented in Table \ref{tab:05}, grouped by their proposed status in previous literature. A complete list of the 30 target forms with their meanings and proposed status is provided in Appendix \ref{sec.07.2}.

\begin{table}[h]
\centering
\caption{Target forms and their proposed status in previous literature}
\label{tab:05}
\begin{tabular}{l p{0.59\linewidth}}
\toprule
\textbf{Category} & \textbf{Forms} \\
\midrule
\textbf{Full verbs} (with suffix counterparts) & \mapu{müle, nie, nge, miaw, tüku, entu, meke, tu, ye, pe, ru, pu} \\
\textbf{Verb roots} (compound participants) & \mapu{el, elu, entu, fal, fem, kintu, kon, meke, miaw, müle, nentu, nge, nie, ntüku, nü, pe, pi, pu, ru, rume, tripa, tu, tüku, tuw, ye} \\
\textbf{Bound suffixes} & \mapu{el, fal, fem, ka, kantu, kiaw, küle, künu, küte, lel, meke, nge, nie, ñma, pe, pu, rume, tu, ül, ye} \\
\textbf{Phonological variants} & \mapu{el, le, lel, ma, nentu, ntüku, ül, yaw} \\
\textbf{Particle/suffix} & \mapu{ka} \\
\bottomrule
\multicolumn{2}{p{16cm}}{\footnotesize Notes on specific forms:
\begin{itemize}
    \item \mapu{entu/nentu}: \mapu{nentu} appears in V1 position as well, indicating that the alternation is not purely positional. The phonological pattern is: \mapu{entu} appears word-initially and in compounds after consonants; \mapu{nentu} appears word-initially (as a variant) and in compounds after vowels and semivowels (\mapu{w, y}).
    \item \mapu{tuw}: Requires further investigation, as it may be analysed as \mapu{tu + w}, where \mapu{w} may be the first-person agentive or the reflexive/reciprocal suffix (see \S\ref{sec.04.7}).
    \item \mapu{kintu}: Derived from \mapu{kin + tu} (lexicalised).
    \item \mapu{rume}: Derived from \mapu{ru + me} (lexicalised when isolated, though less clear in verb forms) (see \S\ref{sec.04.8}).
    \item \mapu{meke}: May derive from \mapu{me + ke} (requires further checking; lexicalised as a verb, less clear as a suffix).
    \item \mapu{ma}: Allomorph of \mapu{ñma}.
    \item \mapu{yaw}: Allomorph of \mapu{kiaw}.
    \item \mapu{le}: Allomorph of \mapu{küle}.
    \item \mapu{lel}: May be an allomorph of \mapu{ül} and/or \mapu{el}; \mapu{el} may in turn be an allomorph of \mapu{ül} (the causative suffix).
\end{itemize}
\vspace{0.2cm}
\textit{Note:} The automatic extraction identified 53 distinct surface forms; the 30 base forms listed in this table are those analysed after consolidating variants during manual verification (see §\ref{sec.03.4}).}
\end{tabular}
\end{table}
\normalsize

\subsection{\label{sec.03.3} Extraction and Annotation}

The monolingual \mapu{Mapudüngun} corpus was processed using an automated extraction script written in Python. The script performed the following steps:

\begin{enumerate}
    \item \textbf{Text normalisation}: All text was converted to lowercase to ensure case-insensitive matching. Additionally, spelling was unified across the corpus following the \textit{Alfabeto Mapuche Unificado} (AMU) graphemary where possible. For example, \mapu{huentru} and \mapu{wentxu} were normalised to \mapu{wentru}; \mapu{machidugugue} to \mapu{machidüngunge}; \mapu{vanten} to \mapu{fanten}; and \mapu{mvleken} to \mapu{müleken}. This step was necessary to reduce orthographic variation across sources and periods, ensuring consistent root recognition by the segmentation algorithm.
    \item \textbf{Lexicon-based segmentation}: The script used a lexicon of \mapu{Mapudüngun} roots (compiled from the sources listed in §\ref{sec.03.1}) to identify and extract all occurrences (individual instances) of the 30 target forms.
    \item \textbf{Positional tagging}: For each occurrence, the script recorded its position within the verbal complex (V1, V2, V3, V4+). Position was determined by the order of roots within a sequence of consecutive verb roots (allowing only spaces or hyphens as separators).
    \item \textbf{Context extraction}: For each occurrence, the script extracted 60 characters of surrounding context for manual verification.
\end{enumerate}

For example, \hyperref[e5]{E.5} shows how the sequence \mapu{leli-nie-y} (in context \mapu{leliniey ñi küg, fey mew kiñelel ayerumekey}) is tagged with \mapu{leli} as V1 and \mapu{nie} as V2, recording the full context for manual verification.

\paragraph{\example{5} \label{e5}} \hfill (\citealp{deaugusta1910}: 198)\\~
\vspace{-10pt}
\begin{enumerate}[label=\alph*.]
\vspace{-24pt}
\item[] \mapuex{leliniey ñi küg, fey mew kiñelel ayerumekey...}\\
\gloss{V1,V2...}\\
`he looks at his hand, then, all of a sudden, she bursts out laughing...'
\end{enumerate}
\normalsize

The script also applied a series of filters to exclude false positives:

\begin{itemize}
    \item Dictionary entries (lines beginning with a hyphen)
    \item Spanish and English loanwords (using a list of common foreign words)
    \item Isolated forms (single-root sequences)
    \item Word-final occurrences of forms that are likely inflectional (\mapu{am} at word end)
\end{itemize}

These filters were designed to reduce noise while preserving genuine occurrences of the target forms. They are necessarily approximate: some genuine occurrences may be excluded (false negatives), and some noise may remain (false positives). This is why manual verification of a sample of occurrences was conducted for each form (see §\ref{sec.03.4}).

The automatic extraction yielded a total of 237,639 raw occurrences across 53 distinct surface forms, distributed by period as shown in Table \ref{tab:06}.

\begin{table}[H]
\centering
\caption{Automatic extraction: raw occurrences by period}
\label{tab:06}
\begin{tabular}{l c c}
\toprule
\textbf{Period} & \textbf{Occurrences} & \textbf{Distinct surface forms} \\
\midrule
Early Contact & 21,984 & 48 \\
Transition & 54,204 & 50 \\
Contemporary & 161,451 & 52 \\
\midrule
\textbf{Total} & \textbf{237,639} & \textbf{53} \\
\bottomrule
\multicolumn{3}{p{12cm}}{\footnotesize Note: ``Occurrences'' = raw instances extracted by the script, before manual verification. ``Distinct surface forms'' = distinct forms extracted, including phonological variants that were tagged separately (e.g., \mapu{kintu}, \mapu{kiñtu}, \mapu{küntu} are counted separately). These raw counts include some false positives and noise; the verified counts after manual filtering are presented in §\ref{sec.04}.} \\
\end{tabular}
\end{table}
\normalsize

The total of 237,639 occurrences is a \emph{raw} count: it includes all instances extracted by the script, before manual verification and filtering. The number of valid occurrences after manual verification is lower, as discussed in §\ref{sec.03.4}.

The extraction and annotation procedure was implemented in two successive morphological analysers, reflecting the evolution of the research presented in this article. The first analyser, \textsc{agma} (A Grammar of Mapuche Analyser), was built entirely on \citeauthor{smeets2008}'s grammar, implementing the 36-slot template as a computational model. The second analyser, \textsc{düngupeyüm}, was developed in response to the limitations of the slot-based model uncovered during the present research. The differences between the two analysers are discussed in §\ref{sec.04.4.1}, and their broader implications are addressed in §\ref{sec.05.5}.

\subsection{\label{sec.03.4} Manual Verification}

Automated extraction, while efficient, is prone to errors such as segmentation artifacts, OCR noise, and false positives from dictionary entries. To ensure data reliability, a manual verification protocol was implemented. In this section, we distinguish between \textbf{forms} (the 30 target items plus their allomorphs, where these were identified as distinct surface forms by the automated extraction) and \textbf{occurrences} (individual instances of a form in the corpus).

\begin{enumerate}
    \item \textbf{Sampling}: For each of the 30 target forms and the allomorphs identified by the automated extraction, up to 60 random lines containing the form were extracted from the corpus. Not all forms yielded 60 valid lines: some yielded fewer (e.g., \mapu{tie}: 7 lines, \mapu{ma}: 9 lines, \mapu{ru}: 13 lines), while others yielded exactly 60 (e.g., \mapu{müle}, \mapu{nge}, \mapu{entu}, \mapu{meke}). The exact number of valid lines per form is reported in Table \ref{tab:07}.
    \item \textbf{Verification}: Each occurrence was manually checked against the following criteria:
    \begin{itemize}
        \item \textbf{Is the form a genuine root/suffix?} Or is it part of a longer word (e.g., \mapu{le} in \mapu{leli} `to look')?
        \item \textbf{Is the form in a naturalistic context?} Or is it a dictionary entry, gloss, or translation?
        \item \textbf{Is the position tag correct?} Does the form occupy the position assigned by the script?
        \item \textbf{Is the form independent?} Does it stand alone as a verb, or is it part of a compound?
    \end{itemize}
    \item \textbf{Classification}: Each verified occurrence was classified into one of the following categories:
    \begin{itemize}
        \item \textbf{Independent verb}: The form appears alone as a verb.
        \item \textbf{Compound V1}: The form appears as the first element of a multi-root sequence.
        \item \textbf{Compound V2/V3/V4}: The form appears in a non-initial position of a multi-root sequence.
        \item \textbf{Noise}: The occurrence is a false positive (dictionary entry, OCR error, etc.).
    \end{itemize}
\end{enumerate}

It is important to note that this is a \textbf{verification process}, not an evaluation: we do not assess the acceptability or grammaticality of the forms, but rather check the accuracy of the automated extraction against the source texts. No inter-annotator agreement testing was conducted, as no additional trained annotators were available for this study. This is acknowledged as a limitation (see §\ref{sec.03.5}).

Table \ref{tab:07} summarises the results of the manual verification for each form, reporting the number of occurrences, the number of distinct forms (types) containing the searched form, and the number of valid lines.\\

\begin{longtable}{@{} p{1.5cm} >{\centering\arraybackslash}p{2.1cm} >{\centering\arraybackslash}p{2.4cm} >{\centering\arraybackslash}p{1.65cm} @{}}
\caption{Manual verification: summary by form}
\label{tab:07} \\
\toprule
\textbf{Form} & \textbf{Occurrences} & \textbf{Distinct forms} & \textbf{Valid lines} \\
\midrule
\endfirsthead
\caption[]{Manual verification: summary by form (continued)} \\
\toprule
\textbf{Form} & \textbf{Occurrences} & \textbf{Distinct forms} & \textbf{Valid lines} \\
\midrule
\endhead
\endfoot
\mapu{müle}   &  81 & 55 & 60 \\
\mapu{le}     &  33 & 32 & 32 \\
\mapu{küle}   &  50 & 48 & 48 \\
\mapu{ka}     &  42 & 36 & 26 \\
\mapu{fem}    &  73 & 35 & 58 \\
\mapu{fal}    &  32 & 30 & 27 \\
\mapu{tu}     &  79 & 72 & 49 \\
\mapu{ye}     &  60 & 50 & 44 \\
\mapu{rume}   &  64 & 51 & 57 \\
\mapu{nge}    & 117 & 95 & 60 \\
\mapu{miaw}   &  79 & 44 & 60 \\
\mapu{kiaw}   &  75 & 58 & 56 \\
\mapu{yaw}    &  57 & 50 & 49 \\
\mapu{kantu}  &  62 & 49 & 55 \\
\mapu{kintu}  &  71 & 55 & 59 \\
\mapu{tuw}    &  74 & 52 & 59 \\
\mapu{nü}     &  51 & 39 & 44 \\
\mapu{pe}     &  47 & 40 & 37 \\
\mapu{pi}     &  74 & 55 & 52 \\
\mapu{ru}     &  15 & 15 & 13 \\
\mapu{tripa}  &  91 & 48 & 37 \\
\mapu{pu}     &  43 & 39 & 31 \\
\mapu{el}     &  43 & 38 & 30 \\
\mapu{ül}     &  47 & 43 & 41 \\
\mapu{lel}    &  45 & 40 & 43 \\
\mapu{elu}    &  69 & 58 & 53 \\
\mapu{ñma}    &  63 & 58 & 55 \\
\mapu{ma}     &  11 & 10 &  9 \\
\mapu{entu}   &  79 & 60 & 60 \\
\mapu{nentu}  &  82 & 68 & 59 \\
\mapu{tüku}   &  77 & 65 & 56 \\
\mapu{ntüku}  &  74 & 59 & 60 \\
\mapu{kon}    &  45 & 37 & 40 \\
\mapu{künu}   &  67 & 63 & 60 \\
\mapu{tie}    &   7 &  5 &  7 \\
\mapu{meke}   &  64 & 64 & 60 \\
\mapu{nie}    &  82 & 57 & 61 \\
\bottomrule
\multicolumn{4}{p{9cm}}{\footnotesize Note: ``Occurrences'' = individual instances of the searched form in the valid lines; ``Distinct forms'' = distinct sub-forms (types) containing the searched form; ``Valid lines'' = lines with a valid occurrence (out of 60 extracted). Forms are listed in the order they appear in the source data. A complete breakdown by period is provided in Appendix \ref{sec.07.3}.} \\
\end{longtable}
\normalsize

The period distribution of the sampled lines reflects the composition of the corpus (see §\ref{sec.03.1}) rather than any deliberate sampling strategy (see \ref{sec.07.3}).

The results of the manual verification were used to calculate positional distributions for each form, which are presented in Section \ref{sec.04}.

\subsection{\label{sec.03.5} Limitations}

Several limitations of the methodology should be acknowledged:

\begin{enumerate}
    \item \textbf{Corpus composition}: The corpus is not balanced across periods. As shown in §\ref{sec.03.1} (Tables \ref{tab:03} and \ref{tab:04}), the Contemporary period is substantially overrepresented compared to the Early Contact and Transition periods. This imbalance reflects the availability of sources rather than a deliberate sampling choice, and it may affect the generalisability of the findings to earlier periods.
    \item \textbf{Genre variation}: The corpus includes both naturalistic texts (narratives, conversations) and metalinguistic materials (dictionaries, grammars). While the latter were excluded when possible during manual verification, they may still have influenced the automated extraction.
    \item \textbf{Lexicon coverage}: The lexicon used for segmentation is not exhaustive. Some roots may have been missed, and some false positives may have been included. This is one reason why the extraction counts are reported as approximate (§\ref{sec.03.3}).
    \item \textbf{Sampling}: The sample of up to 60 lines per form is sufficient for detecting major patterns but may not capture rare or marginal occurrences. Additionally, some forms yielded fewer than 60 valid lines (see Table \ref{tab:07}).
    \item \textbf{Single-annotator verification}: Manual verification was conducted by a single annotator (the author). While the verification protocol was designed to be transparent and systematic, no inter-annotator agreement testing was possible, and the results are therefore subject to individual judgment. Future work with multiple trained annotators would strengthen the reliability of the analysis.
\end{enumerate}

These limitations are addressed in the interpretation of the results (§\ref{sec.04}, §\ref{sec.05}) and in the discussion of future research directions (§\ref{sec.05.6}, §\ref{sec.06}).

\subsubsection{\label{sec.03.5.1} The period imbalance as a descriptive observation}

The period imbalance is not only a limitation but also a descriptive observation about the changing ecology of written \mapu{Mapudüngun}. The corpus composition reflects broader sociolinguistic developments:

\begin{itemize}
    \item \textbf{Early Contact (9 texts, 54,068 tokens)}: Written \mapu{Mapudüngun} was almost entirely produced by European missionaries, primarily for evangelisation and documentation. The texts are largely bilingual (Spanish--\mapu{Mapudüngun}) and reflect missionary orthographic conventions.
    \item \textbf{Transition (11 texts, 162,778 tokens)}: The first extended texts produced by native speakers working with European ethnographers appear, including the autobiography of \mapu{Paskwal Koña}. This period marks a shift from missionary transcription to native testimony.
    \item \textbf{Contemporary (288 texts, 499,941 tokens)}: \mapu{Mapudüngun} writing has expanded dramatically in both quantity and genre diversity. Contemporary texts include poetry, institutional documents, educational materials, legal translations, and digital media, produced largely by \mapu{Mapuche} authors and institutions. This expansion reflects broader language revitalisation efforts.
\end{itemize}

This shift is itself significant: it suggests that the contemporary period represents not only a larger sample but also a qualitatively different stage in the written history of the language. The findings of this study therefore describe primarily \emph{current} \mapu{Mapudüngun} usage, with the earlier periods providing a diachronic baseline that is necessarily more limited. Future research could investigate whether the positional patterns observed in the contemporary corpus are also found in earlier periods, and whether the expansion of written genres has affected the language's morphological structure.

\section{\label{sec.04} Results}

This section presents the results of the positional analysis of 30 target forms across the corpus. It begins with an overview of the positional distribution for each form (§\ref{sec.04.1}), followed by an analysis of independent vs. compound usage (§\ref{sec.04.2}), the continuum from full verb to bound suffix (§\ref{sec.04.3}), phonological conditioning patterns (§\ref{sec.04.4}), and a summary of the compound inventory (§\ref{sec.04.5}). It then presents three detailed case studies: \mapu{nge} in non-initial positions (§\ref{sec.04.6}), the ambiguity of \mapu{tuw} (§\ref{sec.04.7}), and the directional compounding of \mapu{ru} (§\ref{sec.04.8}). These case studies illustrate the empirical and analytical challenges involved in distinguishing compounding from suffixation, and provide further evidence for the continuum model proposed in §\ref{sec.05.2}.

\subsection{\label{sec.04.1} Positional Distribution of Target Forms}

The positional distribution of the 30 target forms is presented in Table \ref{tab:08}. For each form, the table shows the total number of valid occurrences identified through manual verification, the number of occurrences in each position (V1, V2, V3, V4+), and the number of independent verb occurrences.

\begin{longtable}{@{} p{1.5cm} p{1.5cm} >{\centering\arraybackslash}p{1cm} >{\centering\arraybackslash}p{1cm} >{\centering\arraybackslash}p{1cm} >{\centering\arraybackslash}p{1cm} >{\centering\arraybackslash}p{2cm} @{}}
\caption{Positional distribution of target forms}
\label{tab:08} \\
\toprule
\textbf{Form} & \textbf{Total} & \textbf{V1} & \textbf{V2} & \textbf{V3} & \textbf{V4+} & \textbf{Independent} \\
\midrule
\endfirsthead
\caption[]{Positional distribution of target forms (continued)} \\
\toprule
\textbf{Form} & \textbf{Total} & \textbf{V1} & \textbf{V2} & \textbf{V3} & \textbf{V4+} & \textbf{Independent} \\
\midrule
\endhead
\bottomrule
\endfoot
\mapu{müle} & 72 & 71 & 1 & 0 & 0 & 71 \\
\mapu{tripa} & 91 & 70 & 21 & 0 & 0 & 54 \\
\mapu{nge} & 117 & 22 & 72 & 19 & 5 & 21 \\
\mapu{elu} & 68 & 62 & 2 & 4 & 0 & 10 \\
\mapu{fem} & 74 & 71 & 2 & 1 & 0 & 57 \\
\mapu{nentu} & 59 & 54 & 2 & 3 & 0 & 27 \\
\mapu{nü} & 51 & 46 & 4 & 1 & 0 & 12 \\
\mapu{kintu} & 70 & 51 & 18 & 1 & 0 & 19 \\
\mapu{tuw} & 70 & 51 & 18 & 1 & 0 & 19 \\
\mapu{pi} & 74 & 62 & 12 & 0 & 0 & 24 \\
\mapu{kon} & 44 & 33 & 10 & 1 & 0 & 9 \\
\mapu{ye} & 62 & 36 & 13 & 9 & 4 & 14 \\
\mapu{entu} & 79 & 48 & --- & 31 & 0 & 19 \\
\mapu{el} & 44 & 20 & 19 & 5 & 0 & 6 \\
\mapu{pe} & 48 & 25 & 15 & 7 & 1 & 11 \\
\mapu{rume} & 64 & 30 & 24 & 4 & 6 & 19 \\
\mapu{ru} & 15 & 6 & 3 & 5 & 1 & 0 \\
\mapu{meke} & 64 & 18 & 34 & 10 & 2 & 14 \\
\mapu{tie} & 9 & 2 & 5 & 0 & 0 & 2 \\
\mapu{pu} & 42 & 7 & 24 & 7 & 4 & 7 \\
\mapu{tu} & 80 & 10 & 53 & 16 & 1 & 1 \\
\mapu{kantu} & 55 & 1 & 49 & 13 & 0 & 1 \\
\mapu{künu} & 67 & 4 & 53 & 10 & 0 & 0 \\
\mapu{ül} & 48 & 1 & 28 & 16 & 3 & 0 \\
\mapu{fal} & 35 & 0 & 20 & 14 & 1 & 0 \\
\mapu{lel} & 45 & 0 & 39 & 6 & 0 & 0 \\
\mapu{küle} & 50 & 0 & 47 & 3 & 0 & 0 \\
\mapu{le} & 60 & 1\textsuperscript{*} & 47 & 3 & 0 & 0 \\
\mapu{kiaw} & 75 & 0 & 70 & 5 & 0 & 0 \\
\mapu{yaw} & 57 & 0 & 40 & 16 & 1 & 0 \\
\mapu{ñma} & 73 & 0 & 57 & 15 & 1 & 0 \\
\mapu{ma} & 11 & 0 & 10 & 1 & 0 & 0 \\
\mapu{ka} & 32 & 10 & 20 & 1 & 1 & 9 \\
\mapu{ntüku} & 73 & 0 & 70 & 3 & 0 & 0 \\
\bottomrule
\multicolumn{7}{p{11cm}}{\footnotesize Notes: (i) Forms are ordered by V1 percentage (descending), grouping forms with similar positional profiles; this order corresponds to the continuum from full verb (top) to bound suffix (bottom). (ii) The V1 column includes both independent verb usage and compound-initial usage; the Independent column reports the subset of V1 occurrences that are independent verbs. (iii) The single V1 occurrence for \mapu{le} is doubtful and may represent a segmentation artifact (see §\ref{sec.04.3}). (iv) The total number of occurrences varies by form (from 9 for \mapu{tie} to 117 for \mapu{nge}), reflecting both the frequency of the form in the corpus and the uneven sample sizes obtained during manual verification (see §\ref{sec.03.4}).} \\
\end{longtable}
\normalsize

\paragraph{\example{6} \label{e6}}~
\vspace{-10pt}
\begin{enumerate}[label=\alph*.]
\item \label{e6a} \mapuex{ müle \hspace{14pt} -ke \hspace{10pt} -y} \hfill (\citealp{febres1765}) \\
      \gloss{be(LOC) +HAB +3} \\
      `there is/are'
\item \label{e6b} \mapuex{ fem \hspace{6pt} -fal \hspace{6pt} -küle \hspace{1pt} -y } \hfill (de Augusta in \citealp{chandia2014})\\
      \gloss{that +this +ST +3}\\
      `it must be done'; lit.: `that stays [like] this'
\end{enumerate}
\normalsize

As Table \ref{tab:08} shows, \mapu{müle} appears in V1 in 71 out of 72 occurrences (with 71 independent uses), as in \hyperref[e6a]{E.6a}, while \mapu{fal} appears exclusively in V2 and V3 positions (35 occurrences, 0 V1), as illustrated in \hyperref[e6b]{E.6b}. This contrast illustrates the continuum from full verb to bound suffix.

\subsection{\label{sec.04.2} Independent vs. Compound Usage}

A key distinction in the analysis is between independent verb usage (the form appears alone as a verb) and compound usage (the form appears as part of a multi-root sequence). This distinction is central to testing the hypothesis that V1 position may serve as a diagnostic for verb root status. In this section, all counts refer to occurrences (individual instances), not to distinct forms.

Table \ref{tab:09} summarises the forms by their dominant usage pattern. Forms are grouped by whether they appear more frequently as independent verbs (Pattern 1), more frequently as compound V1 (Pattern 2), never independently and predominantly in V2 (Pattern 3), or as a special case (Pattern 4). The notation `(X:Y)` indicates `X` independent verb occurrences and `Y` compound V1 occurrences.

\begin{table}[H]
\centering
\caption{Forms by dominant usage pattern}
\label{tab:09}
\begin{tabular}{ p{2.5cm} p{6cm} p{6cm} }
\toprule
\textbf{Pattern} & \textbf{Forms} & \textbf{Characteristics} \\
\midrule
Independent > Compound V1 & \mapu{müle} (71:7), \mapu{tripa} (54:16), \mapu{nge} (21:1), \mapu{elu} (10:52), \mapu{fem} (57:14) & Predominantly independent verb usage \\
Compound V1 > Independent & \mapu{ye} (14:22), \mapu{entu} (19:29), \mapu{nentu} (27:27), \mapu{pe} (11:14), \mapu{el} (6:14), \mapu{rume} (19:11), \mapu{nü} (12:34) & Forms that appear more frequently as compound modifiers than as independent verbs \\
No independent, V2 dominant & \mapu{pu, tu, kantu, künu, ül, fal, lel, küle, le, kiaw, yaw, ñma, ma} & Forms with no independent usage, predominantly in non-initial positions \\
Particle/suffix & \mapu{ka} & Independent as conjunction, bound as suffix in verbal contexts \\
\bottomrule
\multicolumn{3}{p{15cm}}{\footnotesize Note: The notation `(X:Y)` indicates `X` independent verb occurrences and `Y` compound V1 occurrences. For example, \mapu{müle} (71:7) has 71 independent occurrences and 7 compound V1 occurrences.} \\
\end{tabular}
\end{table}

\paragraph{\example{7} \label{e7}}~
\vspace{-10pt}
\begin{enumerate}[label=\alph*.]
\item \label{e7a} \mapuex{ fem \hspace{6pt} -i} \hfill (Corpus data) \\
      \gloss{that +3}\\
      `that it does / it does that'
\item \label{e7b} \mapuex{ fem \hspace{4pt} -nge \hspace{2pt} -chi } \hfill (de Augusta in \citealp{chandia2014})\\
      \gloss{that +be +ADJ}\\
      `which is [like] that (it is that way)'
\end{enumerate}
\normalsize

For instance, \mapu{fem} appears independently 57 times (\hyperref[e7a]{E.7a}) and as compound V1 14 times (\hyperref[e7b]{E.7b}), illustrating its dual role as both an independent verb and a compound modifier.

The forms \mapu{fal} (see \hyperref[e6b]{E.6b}) and \mapu{fem} are lexicalised forms derived from the demonstrative morphemes \mapu{fa} `this' and \mapu{fe} `that', each attaching one of the causative affixes, \mapu{-l} and \mapu{-m} respectively. This process has generated forms that can be more literally defined as `do this' and `do that', from the interpretation that the causative implies: `cause this', `cause that' (for a discussion on \mapu{fal}, see \citealp{chandia2026b}: §3.2; see also the extended preprint version \citealp{chandia2026a}). Their different grammaticalisation paths — \mapu{fem} retained independence while \mapu{fal} became a bound suffix — illustrate the non-uniform nature of grammaticalisation discussed in §\ref{sec.05.2}.

\subsection{\label{sec.04.3} The Continuum from Full Verb to Bound Suffix}

\begin{figure}[htbp]
\centering
\begin{tikzpicture}
\begin{axis}[
    width=0.85\linewidth,
    height=1.5\linewidth,
    style={font=\footnotesize},
    xbar,
    xmin=0, xmax=100,
    xlabel={V1 percentage},
    ymin=0, ymax=33,
    ytick={1,...,32},
    yticklabels={},
    ytick pos=left,
    ytick style={draw=none},
    bar width=6pt,
    nodes near coords={\pgfmathprintnumber{\pgfplotspointmeta}\%},
    every node near coord/.append style={font=\tiny, anchor=east},
    clip=false,
]

\addplot[fill=blue!20] coordinates {
    (99,1) (95,2) (91,3) (77,4)
};

\addplot[fill=green!50] coordinates {
    (96,5) (89,6) (86,7) (86,8) (84,9) (83,10) (80,11) (80,12) (69,13) (68,14)
};

\addplot[fill=orange!60] coordinates {
    (47,15) (46,16) (33,17) (30,18)
};

\addplot[fill=red!50] coordinates {
    (23,19) (22,20) (13,21) (2,22)
};

\addplot[fill=purple!50] coordinates {
    (7,23) (2,24) (0,25) (0,26) (0,27) (0,28) (0,29) (0,30) (0,31) (0,32)
};

\node[anchor=east, font=\scriptsize] at (axis cs:-5,0.2) {\mapu{müle}};
\node[anchor=east, font=\scriptsize] at (axis cs:-5,1.15) {\mapu{nge}};
\node[anchor=east, font=\scriptsize] at (axis cs:-5,2.2) {\mapu{elu}};
\node[anchor=east, font=\scriptsize] at (axis cs:-5,3.2) {\mapu{tripa}};
\node[anchor=east, font=\scriptsize] at (axis cs:-5,4.6) {\mapu{fem}};
\node[anchor=east, font=\scriptsize] at (axis cs:-5,5.6) {\mapu{nü}};
\node[anchor=east, font=\scriptsize] at (axis cs:-5,6.6) {\mapu{kintu}};
\node[anchor=east, font=\scriptsize] at (axis cs:-5,7.6) {\mapu{tuw}};
\node[anchor=east, font=\scriptsize] at (axis cs:-5,8.6) {\mapu{pi}};
\node[anchor=east, font=\scriptsize] at (axis cs:-5,9.6) {\mapu{nie}};
\node[anchor=east, font=\scriptsize] at (axis cs:-5,10.55) {\mapu{ye}};
\node[anchor=east, font=\scriptsize] at (axis cs:-5,11.6) {\mapu{entu}};
\node[anchor=east, font=\scriptsize] at (axis cs:-5,12.6) {\mapu{el}};
\node[anchor=east, font=\scriptsize] at (axis cs:-5,13.5) {\mapu{pe}};
\node[anchor=east, font=\scriptsize] at (axis cs:-5,15) {\mapu{rume}};
\node[anchor=east, font=\scriptsize] at (axis cs:-5,16) {\mapu{ru}};
\node[anchor=east, font=\scriptsize] at (axis cs:-5,17) {\mapu{ka}};
\node[anchor=east, font=\scriptsize] at (axis cs:-5,18) {\mapu{meke}};
\node[anchor=east, font=\scriptsize] at (axis cs:-5,19.3) {\mapu{pu}};
\node[anchor=east, font=\scriptsize] at (axis cs:-5,20.4) {\mapu{tie}};
\node[anchor=east, font=\scriptsize] at (axis cs:-5,21.4) {\mapu{tu}};
\node[anchor=east, font=\scriptsize] at (axis cs:-5,22.4) {\mapu{kantu}};
\node[anchor=east, font=\scriptsize] at (axis cs:-5,23.85) {\mapu{künu}};
\node[anchor=east, font=\scriptsize] at (axis cs:-5,24.8) {\mapu{ül}};
\node[anchor=east, font=\scriptsize] at (axis cs:-5,25.8) {\mapu{fal}};
\node[anchor=east, font=\scriptsize] at (axis cs:-5,26.8) {\mapu{lel}};
\node[anchor=east, font=\scriptsize] at (axis cs:-5,27.8) {\mapu{küle}};
\node[anchor=east, font=\scriptsize] at (axis cs:-5,28.8) {\mapu{le}};
\node[anchor=east, font=\scriptsize] at (axis cs:-5,29.8) {\mapu{kiaw}};
\node[anchor=east, font=\scriptsize] at (axis cs:-5,30.8) {\mapu{yaw}};
\node[anchor=east, font=\scriptsize] at (axis cs:-5,31.8) {\mapu{ñma}};
\node[anchor=east, font=\scriptsize] at (axis cs:-5,32.8) {\mapu{ma}};

\end{axis}
\end{tikzpicture}
\caption{\footnotesize V1 percentage for each of the 30 target forms, ordered by category. The colours correspond to the five categories identified in the analysis: full verbs (blue), V1-dominant verb roots (green), flexible verb roots (orange), V2-dominant verb roots (red), and bound suffixes (purple). Note that \mapu{nge} appears in the V2-dominant range by V1 percentage, but is grouped with the full verbs due to its high independent usage (21 occurrences) and consistent lexical meaning.}
\label{fig:01}
\end{figure}
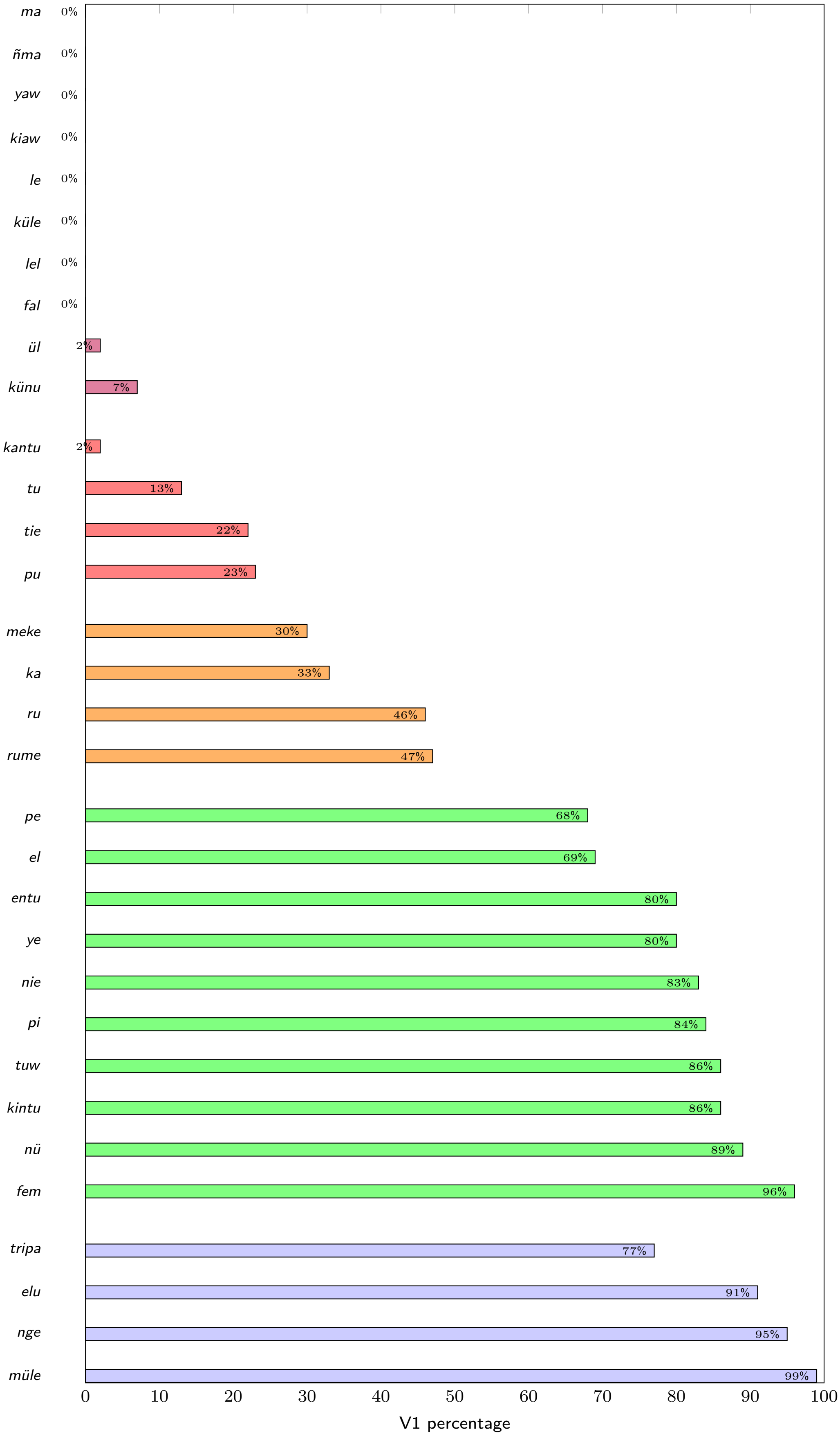

The data suggest a continuum from full verb to bound suffix. This continuum can be described by grouping the forms into five categories, from full verbs to bound suffixes. Each category has a distinct profile. Figure \ref{fig:01} presents the same data in quantitative form, showing the V1 percentage for each of the 30 target forms. The full positional distribution for all 30 forms is presented in Table \ref{tab:08}.

\paragraph{Full verbs (V1\% > 70\%, high independent usage).}
Forms in this group appear predominantly in V1 position and are frequently used as independent verbs. They retain full lexical meaning and behave like ordinary verbs. Examples include \mapu{müle} ($\sim$99\% V1, 71 independent), \mapu{elu} (91\% V1, 10 independent), \mapu{tripa} (77\% V1, 54 independent), and \mapu{nge} ($\sim$19\% V1, 21 independent). The case of \mapu{nge} is instructive: although it appears predominantly in V2 (as a copular verb in compounds), it is included among the full verbs because of its high independent usage and its consistent lexical meaning `to be' across contexts (see §\ref{sec.04.6}).

\paragraph{Verb roots (V1-dominant, compound-initial).}
Forms in this group appear more frequently in V1 than in other positions, but are less consistently independent than full verbs. They function primarily as compound modifiers, though they can also appear independently. Examples include \mapu{fem} (96\% V1, 57 independent), \mapu{nü} (89\% V1, 12 independent), \mapu{kintu} (86\% V1, 19 independent), \mapu{tuw} (86\% V1, 19 independent), \mapu{pi} (84\% V1, 24 independent), \mapu{nie} (83\% V1, 39 independent), \mapu{ye} (80\% V1, 14 independent), \mapu{entu} ($\sim$80\% V1, 19 independent), \mapu{el} (69\% V1, 6 independent), and \mapu{pe} (68\% V1, 11 independent).

To illustrate the gradient nature of the continuum, consider the behaviour of \mapu{ye}, which appears in this category but also shows considerable positional flexibility (Example \ref{e8}).

\paragraph{Verb roots (flexible / balanced).}
Forms in this group show a more balanced distribution across positions. They can appear as independent verbs, compound modifiers, or compound heads, depending on context. Examples include \mapu{rume} (47\% V1, 19 independent), \mapu{ru} (46\% V1, 0 independent), \mapu{ka} (33\% V1, 9 independent), and \mapu{meke} (30\% V1, 14 independent).

\paragraph{Verb roots (V2-dominant, head-preferring).}
Forms in this group appear predominantly in V2 (as compound heads), with limited independent usage. They function primarily as the head of compounds. Examples include \mapu{pu} (23\% V1, 7 independent), \mapu{tie} (22\% V1, 2 independent), \mapu{tu} (13\% V1, 1 independent), and \mapu{kantu} (2\% V1, 1 independent).

\paragraph{Bound suffixes (no V1, no independent usage).}
Forms in this group never appear independently and are restricted to non-initial positions (V2, V3, V4+). They function as bound suffixes. Examples include \mapu{künu} (7\% V1, 0 independent), \mapu{ül} (2\% V1, 0 independent), \mapu{fal} (0\% V1), \mapu{lel} (0\% V1), \mapu{küle} (0\% V1), \mapu{le} (0\% V1, 1 doubtful occurrence), \mapu{kiaw} (0\% V1), \mapu{yaw} (0\% V1), \mapu{ñma} (0\% V1), and \mapu{ma} (0\% V1).

\normalsize

As the chart shows, the forms are distributed along a gradient rather than clustered into discrete categories. There is no clear break between the categories: forms like \mapu{elu} (91\% V1) and \mapu{fem} (96\% V1) are statistically similar, yet they are grouped into different categories by convention. Similarly, \mapu{nge} (19\% V1) shows that a form can have low V1 percentage yet still function as a full verb due to its independence and lexical meaning. At the other end of the scale, \mapu{el} (69\% V1) and \mapu{pe} (68\% V1) sit at the boundary between the V1-dominant and flexible groups. This continuous distribution supports the continuum model proposed in §\ref{sec.05.2}.

\paragraph{\example{8} \label{e8}}~
\vspace{-10pt}
\begin{enumerate}[label=\alph*.]
\item \label{e8a} \mapuex{ püñmo \hspace{44pt} -ye \hspace{16pt} -ñma \hspace{4pt} -fi \hspace{6pt} -ñ } \hfill (\citealp{mosbach1930}) \\
      \gloss{daughter-in-law +carry +EXP +3P +IND.1SG}\\
      `I treat her like a daughter-in-law'; lit.: `I experience carrying her [as a] daughter-in-law'
\item \label{e8b} \mapuex{ küdaw \hspace{2pt} -ye \hspace{16pt} -m} \hfill (\citealp{smeets2008}: 167; 50)\\
      \gloss{work +carry +IVN} \\
      `every time [I] work'; lit.: `on carrying work'
\item \label{e8c} \mapuex{ amu \hspace{2pt} -ye \hspace{12pt} -tu \hspace{13pt} -i \hspace{8pt} -ng \hspace{2pt} -ün} \hfill (\citealp{smeets2008}: 224; 242)\\
      \gloss{go +carry +take +IND +3 +PL}\\
      `they went back taking (something)'
\end{enumerate}
\normalsize

Towards the full-verb end of the continuum, \mapu{müle} appears independently 71 times and almost always in V1 (see \hyperref[e6a]{E.6a}). Towards the bound-suffix end of the continuum, \mapu{fal} — one of the forms discussed in the bound suffixes paragraph above — never appears independently and is restricted to V2/V3 (see \hyperref[e6b]{E.6b}). In between, forms like \mapu{tu} (see \hyperref[e4]{E.4}) and \mapu{ye} (\hyperref[e8]{E.8} above) show varying degrees of independence and positional flexibility. In \hyperref[e8a]{E.8a}, \mapu{ye} appears as a compound head (V2) with the experiencer suffix \mapu{-ñma}; in \hyperref[e8b]{E.8b} it appears as a compound head with the instrumental nominaliser \mapu{-m}\footnote{Under an alternative interpretation, the sequence \mapu{ye-m} may yield `former, past, deceased', as in \mapu{küdaw-yem} `former work' or \mapu{ñi chaw-yem} `my late father'.}; and in \hyperref[e8c]{E.8c} it appears in V3, combined with \mapu{tu} and inflection. This positional flexibility — from V2 to V3 — is consistent with its intermediate position on the continuum.

Notably, \cite{smeets2008}'s analysis of these examples appears inconsistent. In \hyperref[e8b]{E.8b}, she analyses \mapu{ye} as an habituative marker based on its co-occurrence with the instrumental nominaliser \mapu{-m}, rather than as the verb `to carry'. In \hyperref[e8c]{E.8c}, however, she analyses it as the verb `carry', while treating \mapu{tu} as the repetitive/restorative suffix, despite its clear lexical meaning of `taking' in this context. This apparent inconsistency may reflect a recurring pattern in the slot-based approach: the same form is assigned different functions depending on its position and co-occurring elements, rather than being treated as an instance of the same verb root participating in radical concatenation. Under the analysis proposed here, \mapu{ye} is consistently the verb root `to carry', and \mapu{tu} is consistently the verb root `to take', with their functions determined by their position in the compound rather than by slot assignment.

\subsection{\label{sec.04.4} Phonological Conditioning}

Several forms exhibit phonologically conditioned allomorphy. The patterns are summarised in Table \ref{tab:10}.

\begin{table}[htbp]
\centering
\caption{Phonological conditioning of forms and suffixes}
\label{tab:10}
\begin{tabular}{@{} l c c l @{}}
\toprule
\textbf{Full verb / form} & \textbf{After consonants} & \textbf{After vowels} & \textbf{Examples} \\
\midrule
 \mapu{müle → küle / le} & \mapu{-küle-} & \mapu{-le-} & \mapu{af\textbf{küle}y} vs. \mapu{amu\textbf{le}n} \\
 \mapu{miaw → kiaw / yaw} & \mapu{-kiaw-} & \mapu{-yaw-} & \mapu{traf\textbf{kiaw}ün} vs. \mapu{tripa\textbf{yaw}ün} \\
 \mapu{tüku → tüku / ntüku} & \mapu{-tüku-} & \mapu{-ntüku-} & \mapu{duam\textbf{tüku}n} vs. \mapu{künu\textbf{ntüku}n} \\
 \mapu{entu → entu / nentu} & \mapu{-entu-} & \mapu{-nentu-} & \mapu{traf\textbf{entu}n} vs. \mapu{chafo\textbf{nentu}n} \\
 \midrule
 \mapu{ñma} (bound suffix) & \mapu{-ma-} & \mapu{-ñma-} & \mapu{wün\textbf{ma}lu} vs. \mapu{pu\textbf{ñma}tun} \\
 \bottomrule
 \multicolumn{4}{p{12cm}}{\footnotesize Note: The forms in the first four rows have corresponding full verbs (\mapu{müle} `be', \mapu{miaw} `wander', \mapu{tüku} `put', \mapu{entu} `take out'). The last row, \mapu{ñma}, has no corresponding full verb and is analysed as a bound suffix with phonologically conditioned allomorphy.} \\
\end{tabular}
\end{table}

The forms in Table \ref{tab:10} fall into three groups, reflecting different types of alternation.

The first group involves forms that have a corresponding full verb and have developed a specialised grammatical function: \mapu{küle}/\mapu{le} (from \mapu{müle} `be') and \mapu{kiaw}/\mapu{yaw} (from \mapu{miaw} `wander'). In these cases, the alternation reflects the grammaticalisation of the verb into a more specialised function (stative for \mapu{küle}/\mapu{le}; ambulative for \mapu{kiaw}/\mapu{yaw}). This is consistent with the continuum model proposed in §\ref{sec.05.2}.

The second group involves verb roots that show an epenthetic consonant in specific phonological environments but retain their full verbal identity: \mapu{tüku}/\mapu{ntüku} and \mapu{entu}/\mapu{nentu}. The \mapu{n} is inserted in V2 position after a vowel-final root to avoid vowel hiatus. Crucially, neither \mapu{ntüku} nor \mapu{nentu} has ever been analysed as a suffix: they are phonological variants of the same verb root, and both appear in V1 position as independent or compound-initial verbs. This is the clearest evidence that the alternation is purely phonological, not morphological.

The third group involves \mapu{ñma}/\mapu{ma}, a bound suffix with no corresponding full verb. Its alternation is purely phonological (\mapu{-ma-} after consonants, \mapu{-ñma-} after vowels). This is the only form in Table \ref{tab:10} that is a fully grammaticalised suffix.

\paragraph{\example{9} \label{e9}}~
\vspace{-10pt}
\begin{enumerate}[label=\alph*.]
\item \label{e9a} \mapuex{ kutran \hspace{2pt} -küle \hspace{1pt} -n} \hfill (Corpus data) \\
      \gloss{illness +be.ST +INF} \\
      `to be sick'
\item \label{e9b} \mapuex{ alü \hspace{10pt} -le \hspace{4pt} -y} \hfill (Corpus data) \\
      \gloss{much +be.ST +3} \\
      `it is a long way'
\item \label{e9c} \mapuex{ tüku \hspace{1pt}-fi \hspace{7pt} -n} \hfill (Corpus data) \\
      \gloss{put +3P +IND.1SG} \\
      `I put it'
\item \label{e9d} \mapuex{ fey \hspace{8pt} -pi \hspace{6pt} -ntüku -y} \hfill (\citealp{smeets2008}: 441; 54) \\
      \gloss{that +say +put +3} \\
      `he got the message across'; lit.: `he put that said'
\end{enumerate}
\normalsize

Example \hyperref[e9]{E.9} illustrates two distinct types of surface alternation in the \mapu{Mapudüngun} verbal complex. First, the stative form appears as \mapu{-küle-} after a consonant in \hyperref[e9a]{E.9a} (\mapu{kutran-küle-n}) and as \mapu{-le-} after a vowel in \hyperref[e9b]{E.9b} (\mapu{alü-le-y}). This alternation is phonologically conditioned: the initial syllable \mapu{kü-} is retained after consonants and dropped after vowels. Second, the verb root \mapu{tüku} `to put' appears in its base form in V1 position in \hyperref[e9c]{E.9c}, but when it occurs in V2 position after a vowel-final root, as in \hyperref[e9d]{E.9d}, an epenthetic \mapu{n} is inserted, yielding \mapu{-ntüku-}. This epenthesis serves to avoid vowel hiatus across root boundaries. Both alternations are phonological in nature, but they affect different types of elements: the stative form in the first case, and the verb root \mapu{tüku} (a compound member) in the second. Crucially, the alternation affecting \mapu{tüku} is consistent with the analysis of this form as a verb root participating in compounding, rather than a suffix with a fixed form.

The alternation between \mapu{entu} and \mapu{nentu} is less clear than the others, as \mapu{nentu} also, and very often, appears in V1 (word initial) position. This suggests that the alternation may involve lexical or morphological factors in addition to phonology.

\subsubsection{\label{sec.04.4.1} From `AGMA' to `düngupeyüm': A Methodological Shift}

The forms in Table \ref{tab:10} illustrate a methodological shift that emerged from the research presented in this article. The first analyser developed for \mapu{Mapudüngun}, \textsc{agma} (A Grammar of Mapuche Analyser), was built entirely on \cite{smeets2008}'s grammar, implementing the 36-slot template as a computational model. However, applying this model to the corpus revealed recurrent problems: the same forms were assigned to different slots depending on their function, and the proliferation of homophonous suffixes obscured their underlying identity. These problems motivated the research presented here.

The second analyser, \textsc{düngupeyüm},\footnote{\mapu{Düngupeyüm} is a \mapu{Mapudüngun} word meaning something like `instrument for language' or `language tool' (\mapu{düngu} `speech, matter, language' + \mapu{-peyüm} `instrument').} has been designed in response to these findings. It adopts a \textbf{lexical-based tagging approach}: forms are tagged by their lexical meaning (e.g., \mapu{müle} as `be', \mapu{miaw} as `wander', \mapu{tüku} as `put', \mapu{entu} as `take out'), not by their surface form or by the function they perform in a specific construction. The alternations \mapu{küle}/\mapu{le} and \mapu{kiaw}/\mapu{yaw} are collected as suffixes because of their change of form when specialising as suffixes, while \mapu{tüku}/\mapu{ntüku} and \mapu{entu}/\mapu{nentu} are analysed as phonologically conditioned variants of the same underlying verb root, not as separate suffixes. The exception is \mapu{ñma}/\mapu{ma}, which has no full verb counterpart and is analysed as a bound suffix.

This shift from a grammar-based analyser (\textsc{agma}) to a research-based analyser (\textsc{düngupeyüm}) illustrates how theoretical advances can inform computational tools, and vice versa: the analyser served both as a practical instrument and as a diagnostic for the theory. The implications of this shift for morphological analysis are discussed further in §\ref{sec.05.5}.

\subsection{\label{sec.04.5} Compound Inventory}

From the corpus, over 450 compound types formed through radical concatenation have been identified. The 450+ compounds were identified across the manually verified occurrences (see §\ref{sec.03.4}); because some forms yielded fewer than 60 valid lines, the compound inventory is necessarily approximate. A selection of representative compounds is presented in Table \ref{tab:11}, organised by the position of the target forms.

\begin{table}[htbp]
\centering
\caption{Representative compounds (selection)}
\label{tab:11}
\begin{tabular}{p{0.18\linewidth} p{0.26\linewidth} p{0.38\linewidth} }
\toprule
\textbf{Compound} & \textbf{Components} & \textbf{Meaning} \\
\midrule
 \mapu{kimeltüku} & \mapu{kim + el + tüku} & 'to disclose, to reveal' (to put the given knowledge) \\
 \mapu{konturukange} & \mapu{kon + tu + ruka + nge} & 'to burst in, to invade a house' (to be a house entered) \\
 \mapu{tripafem} & \mapu{tripa + fem} & 'that something in a distance leaves / to leave immediately' \\
 \mapu{kümelkanie} & \mapu{küme + l + ka + nie} & 'to treat someone/something well' (to make good while having) \\
 \mapu{pepilkünu} & \mapu{pepi + l + künu} & 'to make something possible' (to be able to leave [in certain manner]) \\
 \bottomrule
\multicolumn{3}{p{14cm}}{\footnotesize Note: The causative \mapu{-l-} in \mapu{küme-l-ka-nie} and \mapu{pepi-l-künu} is analysed as the verb \mapu{el} `to leave' in a compounding position, rather than as a bound suffix. This is consistent with the lexical-based tagging approach adopted in this study (see §\ref{sec.04.4.1}).}
\end{tabular}
\end{table}
\normalsize

\paragraph{\example{10} \label{e10}} \hfill {\footnotesize (de Augusta in \citealp{chandia2014})} \\
\vspace{-10pt}
\begin{enumerate}[label=\alph*.]
\vspace{-31.1pt}
\item[] \mapuex{ kim \hspace{9pt} -el \hspace{15pt} -tüku \hspace{4pt} -n}\\
\gloss{ wise +leave +put +INF}\\
`to disclose, to bear witness to'
\end{enumerate}
\normalsize

The compounds in Table \ref{tab:11} are consistent with the recursive nature of radical concatenation. For instance, \mapu{kim-el-tüku}, analysed in \hyperref[e10]{E.10}, combines three verb roots — \mapu{kim} `wise' (verbalised as `to know'), \mapu{el} `to leave', and \mapu{tüku} `to put' — to form a complex predicate meaning `to disclose, to reveal, to bear witness to'. The compositional meaning appears transparent: `to put (someone) in a state of having been left wise/knowing', i.e., `to make known, to reveal'.

Such compounds suggest that radical concatenation is recursive: compounds can be extended by adding more roots, resulting in structures of three or more elements. For example, \mapu{küme-l-ka-nie-} combines an adjective (\mapu{küme} `good'), the causative verb \mapu{el} in its reduced form \mapu{-l-}, the continuative \mapu{ka}, and a verb root (\mapu{nie} `to have') to form a complex predicate meaning `to keep (something) good'. The recursive structure is hierarchical, not linear: the compound is built up layer by layer, with each element modifying or specifying the preceding one.

\subsection{\label{sec.04.6} \mapu{nge} in Non-Initial Positions}

The form \mapu{nge} provides a useful test case for the distinction between verb roots and suffixes. In \cite{smeets2008}'s analysis, \mapu{-nge-} is treated as a passive suffix (slot 23) and as a verbaliser (slot 36). However, \mapu{nge} also occurs as an independent verb (`to be'), raising the question of whether its non-initial occurrences are instances of suffixation or compounding. In this section, all counts refer to occurrences (individual instances), not to distinct forms.

To test this, a sample of 60 valid occurrences of \mapu{nge} in non-initial positions (V2, V3, V4) was manually analysed (see Table \ref{tab:07} for the sample size). Each occurrence was segmented and glossed, with \mapu{nge} consistently glossed as `be' to avoid prejudging its function. The results are presented in Table \ref{tab:12}.

\begin{table}[htbp]
\centering
\caption{Classification of \mapu{nge} in non-initial positions}
\label{tab:12}
\begin{tabular}{l c c c c c}
\toprule
\textbf{Preceding root category} & \textbf{Total} & \textbf{Compound} & \textbf{Passive} & \textbf{Verbaliser} & \textbf{Ambiguous} \\
\midrule
Transitive verb        & 20 & 15 & 5 & 0 & 0 \\
Intransitive verb      & 5  & 5  & 0      & 0 & 0 \\
Adjective              & 15 & 15 & 0      & 0 & 0 \\
Noun                   & 10 & 10 & 0      & 0 & 0 \\
Adverb/demonstrative   & 10 & 10 & 0      & 0 & 0 \\
\midrule
\multicolumn{1}{l}{\textbf{Total}} & \textbf{60} & \textbf{55} & \textbf{5} & \textbf{0} & \textbf{0} \\
\bottomrule
\end{tabular}
\end{table}

The data indicate that \mapu{nge} combines with a range of preceding roots, including transitive verbs, intransitive verbs, adjectives, nouns, and adverbs. In all cases, the literal gloss `be' appears semantically appropriate. This is consistent with the analysis of \mapu{nge} as a verb root forming compounds, rather than a bound suffix with a specialised grammatical function.

The few occurrences that admit a passive reading (e.g., \mapu{elu-nge-n} `I was given') involve transitive verb roots. However, even in these cases, the passive reading arises from the combination of \mapu{nge} with a transitive verb root, not from \mapu{nge} itself functioning as a passive marker. This is consistent with what the radical concatenation model predicts: the meaning of the compound is compositional, not determined by a fixed suffix function (cf. \citealp{zuniga2006}; \citealp{lehmann1995}).

The occurrence of \mapu{nge} with intransitive verbs (e.g., \mapu{tremü-nge-ki-y-u} `you both are grown up') is particularly significant: intransitive verbs cannot be passivised, which makes a passive analysis unlikely for these cases. The consistent meaning `to be' across all contexts is consistent with the analysis of \mapu{nge} as a verb root.

\paragraph{\example{11} \label{e11}}~
\vspace{-10pt}
\begin{enumerate}[label=\alph*.]
\item \label{e11a} \mapuex{ nentu \hspace{14pt} -nge \hspace{2pt} -y} \hfill (Corpus data) \\
      \gloss{take.out +be +3} \\
      `it is taken out'
\item \label{e11b} \mapuex{ tremü \hspace{1pt}-nge \hspace{2pt} -ki \hspace{10pt} -y \hspace{10pt} -u} \hfill (AVENUE corpus, cf. \citealp{avenue2005}) \\
      \gloss{grow +be +HAB +IND +DL} \\
      `you both are grown up'
\item \label{e11c} \mapuex{ küme \hspace{1pt} -nge \hspace{1pt} -y} \hfill (Corpus data) \\
      \gloss{good +be +3} \\
      `it is good'
\item \label{e11d} \mapuex{ machi \hspace{6pt} -nge \hspace{2pt} -la \hspace{10pt} -n} \hfill (\citealp{mosbach1930}) \\
      \gloss{shaman +be +NEG +IND.1SG} \\
      `I am not a \mapu{machi}'
\item \label{e11e} \mapuex{ fem \hspace{4pt} -nge \hspace{2pt} -y} \hfill (Corpus data) \\
      \gloss{that +be +3} \\
      `it is thus'; lit.: `it is that'
\end{enumerate}
\normalsize

The examples in \hyperref[e11]{E.11} illustrate the range of contexts in which \mapu{nge} appears in non-initial positions (Table \ref{tab:12}). In \hyperref[e11a]{E.11a}, \mapu{nge} combines with the transitive verb root \mapu{nentu} `to take out', yielding a form that admits a passive reading (`it is taken out'). However, this passive reading is not inherent to \mapu{nge} itself; it arises from the combination of a transitive verb root with the verb `to be' functioning as a passive auxiliary. This is supported by the observation that \mapu{Pascual Koña} (\citealp{mosbach1930}) uses the same surface form with two different meanings, corresponding to two different analyses: either \mapu{nentu-nge-y} `take.out + be + 3' (`it is taken out'), or \mapu{ne-ntu-nge-y} `have + take + be + 3' (`it was applied'), where \mapu{ne} is a reduced form of \mapu{nie} `to have'. This ambiguity is consistent with the analysis of \mapu{nge} as a verb root rather than a passive suffix: the passive interpretation is contextual, not grammaticalised in \mapu{nge} itself.

Importantly, \hyperref[e11b]{E.11b} shows that \mapu{nge} also combines with intransitive verb roots, as in \mapu{tremü-nge-ki-y-u} `you both are grown up'. Since intransitive verbs cannot be passivised, this makes a passive analysis unlikely for these cases. The remaining examples further illustrate the range of \mapu{nge}'s combinatorial possibilities: with an adjective (\hyperref[e11c]{E.11c}), with a noun (\hyperref[e11d]{E.11d}), and with a demonstrative (\hyperref[e11e]{E.11e}). In all cases, \mapu{nge} consistently contributes the lexical meaning `to be', which is consistent with its analysis as a verb root in compounds rather than a passive suffix or verbaliser.

\paragraph{Methodological note.}
The analysis of \mapu{nge} presented here illustrates the lexical-based tagging approach adopted in this study (see §\ref{sec.04.4.1}): \mapu{nge} is tagged as the verb `be', regardless of the function it performs in a specific construction. The passive reading, when it arises, is a contextual interpretation, not a grammaticalised function of \mapu{nge} itself.

One observation is worth noting, although it requires further research before a definitive analysis can be offered. The form \mapu{-nge} also appears as the imperative \textsc{2sg} marker, alongside \mapu{-m-ø-ün} (\textsc{imp.2pl}), \mapu{-chi} (\textsc{imp.1sg}), and \mapu{-pe} (\textsc{imp.3}). Because \mapu{-nge} is homophonous with the copular verb `be', it is unclear whether the imperative use is a separate grammaticalised marker or simply the copula in imperative context. For example, \mapu{püra-kawellu-nge} `get on your horse' (\citealp{smeets2008}: 186; 33) can be read literally as `be up on your horse', with the imperative meaning arising from the verbal inflection rather than from a separate morpheme. This alternative reading is not conclusive — further research is needed — but it is consistent with the copular meaning of \mapu{nge} observed elsewhere and may remove the need to posit a separate imperative function. It is noted here as an open question (see §\ref{sec.05.5}).

\subsection{\label{sec.04.7} \mapu{tuw}: Ambiguity Between Verb Root and Suffix Sequence}

The form \mapu{tuw} illustrates a recurring challenge in the analysis of \mapu{Mapudüngun} verbal morphology: the boundary between verb roots and suffix sequences is not always clear. While dictionary sources list \mapu{tuw} as a separate verb root meaning `to come from, to originate from, to begin' (\citealp{smeets2008}; Augusta 1916; Febrés 1765), the form can also be analysed as \mapu{tu} + \mapu{w}, where \mapu{w} is most probably the reflexive/reciprocal suffix, though it could also be the 1st person agentive suffix. In this section, all counts refer to occurrences (individual instances), not to distinct forms.

To investigate this ambiguity, a sample of 53 valid occurrences of \mapu{tuw} (of which only 10 are in initial positions) was manually analysed (see Table \ref{tab:07} for the sample size). The results are summarised in Table \ref{tab:13}.

\begin{table}[htbp]
\centering
\caption{Analysis of \mapu{tuw} occurrences}
\label{tab:13}
\begin{tabular}{p{0.22\linewidth} p{0.14\linewidth} p{0.48\linewidth} }
\toprule
\textbf{Analysis} & \textbf{Occurrences} & \textbf{Examples (with translations)} \\
\midrule
Verb root `to come from, originate, begin' & 2 (confirmed) & \mapu{tuwülael} `where it would begin'; \mapu{tuwün} `I begin / I come from' \\
\mapu{tu + w} (reflexive/reciprocal) & Many & \mapu{allkütuwün} `I hear myself'; \mapu{düngutuwün} `I speak to myself' \\
\mapu{tu + w} (1st person agent) & Possible & \mapu{tuwün} `I begin' / `I take myself'; \mapu{tuwkefel} `the one that would be taken / begun' \\
Ambiguous / unconfirmed & Many & \mapu{adeltuwingün} `they came to an agreement' (?) / `they entered into an agreement' (?); \mapu{datuwiy} `he begun to medicate' (?) / `he medicate himself' (?) \\
\bottomrule
\multicolumn{3}{p{14cm}}{\footnotesize Note: The category counts are necessarily approximate. Only 2 occurrences can be confirmed as the verb root `to come from, originate, begin'; most occurrences can be plausibly analysed as \mapu{tu + w}, but the specific function of \mapu{w} (reflexive/reciprocal vs. 1st person agent) is not always determinable from context. Translations with `(?)' indicate that the meaning is uncertain and depends on the analysis adopted.} \\
\end{tabular}
\end{table}
\normalsize

The examples in \hyperref[e12]{E.12} illustrate the ambiguity of the form \mapu{tuw}. In \hyperref[e12a]{E.12a}, the form \mapu{tuw} in \mapu{tuw-ül-a-el} `where it would begin' is best analysed as the verb root \mapu{tuw} `to begin, to originate' followed by the causative marker \mapu{-ül-}, the future marker \mapu{-a-}, and the object verbal noun \mapu{-el}. In \hyperref[e12b]{E.12b}, however, the same surface form \mapu{tuw} (here segmented as \mapu{tu-w}) is best analysed as \mapu{tu} `to take' (functioning as an applicative) followed by the reflexive/reciprocal marker \mapu{-w-}, yielding \mapu{allkü-tu-w-ün} `I hear myself' (lit. `I take hearing for myself'). The same surface form \mapu{tuw} thus admits two different analyses depending on context. Notably, nothing prevents analysing \hyperref[e12a]{E.12a} as \mapu{tu-w} with a reflexive/reciprocal interpretation (e.g., `to take oneself to the beginning'), which would yield a semantically similar result.

\paragraph{\example{12} \label{e12}}~
\vspace{-10pt}
\begin{enumerate}[label=\alph*.]
\item \label{e12a} \mapuex{ tuw \hspace{8pt} -ül \hspace{8pt} -a \hspace{12pt} -el} \hfill (\citealp{mineduc2005ad}) \\
      \gloss{begin +CA +FUT +OVN} \\
      `where it would begin'
\item \label{e12b} \mapuex{ allkü \hspace{6pt} -tu \hspace{10pt} -w \hspace{12pt} -ün} \hfill (\citealp{aldunate-lienlaf2002}) \\
      \gloss{hear +take +REF +IND.1SG} \\
      `I hear myself'
\end{enumerate}
\normalsize

The dictionary evidence supports the verb root analysis, but the corpus evidence is inconclusive. Many occurrences can be plausibly analysed as \mapu{tu + w}, particularly where the context suggests a reflexive or reciprocal reading. This ambiguity highlights a more general problem: the same surface form can be interpreted as either a verb root or a combination of a root and a suffix, depending on the analytical framework adopted (cf. \citealp{hopper_traugott2003} on the gradual nature of grammaticalisation). This case suggests that some forms may occupy an intermediate position on the continuum between verb root and bound suffix, and that the distinction between compounding and suffixation is not always categorical. Future research incorporating phonological tests (see §\ref{sec.05.6}) would be needed to resolve the status of \mapu{tuw} definitively.

\paragraph{Methodological note.}
The case of \mapu{tuw} raises a specific challenge for the lexical-based tagging approach adopted in this study (see §\ref{sec.04.4.1}). When the surface form is ambiguous between a verb root (\mapu{tuw} `to begin, originate') and a sequence of root + marker (\mapu{tu + w}), the analyser \textsc{düngupeyüm} adopts the latter analysis, treating \mapu{tuw} as \mapu{tu} `to take' followed by the reflexive/reciprocal marker \mapu{-w-}. The verb root \mapu{tuw} is not included as a separate lexical entry in the analyser. This decision is motivated by two considerations. First, the majority of occurrences admit the \mapu{tu + w} analysis; only 2 occurrences can be confirmed as the verb root \mapu{tuw}. Second, including \mapu{tuw} as a separate root would create overgeneration: the analyser would produce two possible analyses for the same surface form, introducing ambiguity where none is necessary. The decision to favour the compositional analysis reflects the general principle that, in the absence of clear evidence for a separate lexical entry, the analyser prefers the more parsimonious analysis. Further research — particularly phonological tests — would be needed to determine whether \mapu{tuw} should be recognised as a distinct verb root (see §\ref{sec.05.5}).

\subsection{\label{sec.04.8} \mapu{ru} and Directional Compounding}

The verb root \mapu{ru} `to pass, to go through' shows a strong preference for appearing with directional markers, particularly \mapu{-pu} (locative), \mapu{-me} (andative), and \mapu{-pa} (venitive). This pattern provides insight into the relationship between verb roots and directional markers in \mapu{Mapudüngun} compounding. In this section, all counts refer to occurrences (individual instances), not to distinct forms.

A sample of 120 occurrences of \mapu{ru} in non-initial positions was analysed (see Table \ref{tab:07} for the sample size). The results are summarised in Table \ref{tab:14}.

\begin{table}[htbp]
\centering
\caption{Distribution of \mapu{ru} with directional markers}
\vspace{0.2cm}
\label{tab:14}
\begin{tabular}{l c l}
\toprule
\textbf{Form} & \textbf{Occurrences (approx.)} & \textbf{Meaning/Function} \\
\midrule
\mapu{ru-pu} & Most & `to pass through' + locative → `along, through' \\
\mapu{ru-me} & Several & `to pass through' + andative → lexicalised as \mapu{rume} \\
\mapu{ru-pa} & Few & `to pass through' + venitive \\
\mapu{ru} alone & Very few & `to pass' (rare) \\
\mapu{rüpü} & Lexicalised & Noun `road, path' (from \mapu{ru + pu}) \\
\bottomrule
\multicolumn{3}{p{13cm}}{\footnotesize Note: The counts are necessarily approximate; the category labels (``most'', ``several'', ``few'', ``very few'') reflect the relative frequency observed in the sample. The form \mapu{ru} rarely appears without a directional marker.} \\
\end{tabular}
\end{table}
\normalsize

The overwhelming majority of \mapu{ru} occurrences appear with directional markers. This suggests that \mapu{ru} is a verb root that typically requires directional specification to form a complete predicate, consistent with the analysis of directional markers as verb roots participating in radical concatenation (cf. \citealp{zuniga2006}; \citealp{baker1988} on incorporation).

The compound \mapu{ru-me} has undergone lexicalisation in some contexts, yielding the adverb \mapu{rume} (`very, even, at least') and the suddenness suffix \mapu{-rume-}. Similarly, \mapu{ru-pu} has lexicalised as the noun \mapu{rüpü} (`road, path') in some contexts. These lexicalised forms provide evidence for the diachronic development of compounds into grammatical markers, supporting the grammaticalisation continuum proposed in §\ref{sec.05.2} (cf. \citealp{hopper_traugott2003}; \citealp{lehmann1995}).

\paragraph{\example{13} \label{e13}}~
\vspace{-10pt}
\begin{enumerate}[label=\alph*.]
\item \label{e13a} \mapuex{ fe \hspace{12pt} -le \hspace{8pt} -ru \hspace{8pt} -pu \hspace{20pt} -y } \hfill (AVENUE corpus, cf. \citealp{avenue2005}) \\
      \gloss{that +ST +pass +arrive +3} \\
      `it is that way along'
\item \label{e13b} \mapuex{ kiñe ofida rume \hspace{10pt} kulli -e-n} \hfill (Febrés in \citealp{chandia2014}) \\
      \gloss{one ship at.least pay +me} \\
      `pay me at least one ship'
\item \label{e13c} \mapuex{ nag \hspace{8pt} -rume \hspace{1pt}-y} \hfill (\citealp{mosbach1930}) \\
      \gloss{down +SUD +3} \\
      `it suddenly came down'
\item \label{e13d} \mapuex{ traf \hspace{3pt} -ün \hspace{2pt} rüpü} \hfill (de Augusta in \citealp{chandia2014}) \\
      \gloss{join +INF road} \\
      `crossroads' (lit. `joined road')
\end{enumerate}
\normalsize

\hyperref[e13a]{E.13a} illustrates \mapu{ru-pu} in the verb \mapu{felerupuy} `it is that way along'. \hyperref[e13b]{E.13b} shows the lexicalised adverb \mapu{rume} (`very, even, at least') in one of its various meanings. Also lexicalised, as a suffix this time, \mapu{-rume-} appears in \hyperref[e13c]{E.13c}. The compound \mapu{ru-pu} has also lexicalised as the noun \mapu{rüpü} `road, path', shown in \hyperref[e13d]{E.13d}, where it appears as the head of a noun phrase.

Regarding the use of \mapu{-rume-} as a suddenness suffix, a detailed review of \mapu{Pascual Koña}'s memoirs (\citealp{mosbach1930}) suggests that the suddenness reading may be an overgeneralisation. In this text, there are 47 distinct forms containing \mapu{rume}, appearing 284 times in total. Of these:
\begin{itemize}
    \item 198 occurrences are the adverbial form \mapu{rume};
    \item 51 occurrences have \mapu{rume} in V1 position, none of which can be considered to be the sudden suffix;
    \item of the remaining 34 occurrences, only 9 bear a clear sudden implication:
\end{itemize}
\begin{quote}
\mapu{femrumeymi} \textsc{that +ca +sud}\footnote{The bimorpheme \mapu{rume} is glossed as `suddenness' (\textsc{sud}) in these examples, reflecting its synchronic function. Its compositional origin is \mapu{ru} `to pass, to go through' + \mapu{-me} `andative', which would be glossed as `pass \textsc{+and}' in a neutral morphological analysis.}\textsc{+ind +2 +sg} \ `that happened so unexpectedly' \\
\mapu{kutranrumey} \textsc{illness +sud +ind +3} \ `he suddenly fell ill' \\
\mapu{larumeafuy} \textsc{dead +sud +fut +ri +ind +3} \ `he will die suddenly' \\
\mapu{larumey} \textsc{dead +sud +ind +3} \ `she suddenly collapsed as if dead' \\
\mapu{lefanürumey} \textsc{fast +sit +sud +ind +3} \ `suddenly, he sat down' \\
\mapu{nagparumey} \textsc{down +ven +sud +ind +3} \ `suddenly, he got down' \\
\mapu{nagrumey} \textsc{down +sud +ind +3} \ `suddenly, it went down' \\
\mapu{niepüñeñrumeingu} \textsc{have +child +sud +ind +3 +dl} \ `they found themselves, quite unexpectedly, full of hope' \\
\mapu{purumerkey} \textsc{arrive +sud +evd +ind +3} \ `he arrived unexpectedly'
\end{quote}

This distribution suggests that the suddenness reading is a contextual interpretation that arises in specific environments rather than a fully grammaticalised suffix. The vast majority of \mapu{rume} occurrences retain a compositional or adverbial meaning, supporting the view that even forms that have undergone some degree of lexicalisation may retain transparent compositional structure in most contexts.

\paragraph{Methodological note.}
The case of \mapu{ru} illustrates another challenge for the lexical-based tagging approach adopted in this study (see §\ref{sec.04.4.1}). When \mapu{ru} appears with a directional marker, the analyser \textsc{düngupeyüm} treats the resulting sequence as two separate lexical items — \mapu{ru} `to pass' + \mapu{-pu} `arrive', \mapu{ru} + \mapu{-me} `andative', \mapu{ru} + \mapu{-pa} `venitive' — rather than as a single lexicalised form. The one exception is \mapu{rüpü} `road, path', which has been lexicalised as a noun and is therefore treated as a single lexical entry. Similarly, the adverb \mapu{rume} is treated as a separate entry, since it no longer functions as a compositional combination of \mapu{ru} + \mapu{-me} in most contexts. The decision to treat \mapu{ru} + directional markers as compositional (rather than as lexicalised) reflects the general principle that, in the absence of clear evidence for lexicalisation, the analyser prefers the compositional analysis. Further research — particularly on the frequency and productivity of \mapu{ru} + directional combinations — would be needed to refine this treatment (see §\ref{sec.05.5}).
 
\section{\label{sec.05} Discussion}

This section discusses the theoretical implications of the positional distribution data presented in Section \ref{sec.04}. It begins by examining the correlation between position and function, suggesting that V1 position may serve as a diagnostic for verb root status while restriction to non-initial positions is consistent with suffixation. It then presents the continuum from full verb to bound suffix as a model of grammaticalisation in \mapu{Mapudüngun} verbal morphology. The section revisits \cite{smeets2008}'s 36-slot template in light of the empirical findings, comparing the results with \cite{zuniga2006}'s radical concatenation model. It also discusses the methodological consequences of the analysis for the design of morphological analysers, particularly the shift from a grammar-based approach (\textsc{agma}) to a research-based approach (\textsc{düngupeyüm}). Finally, it addresses the theoretical implications for the typology of polysynthetic languages and outlines directions for future research.

The case studies presented in §\ref{sec.04.6}–§\ref{sec.04.8} provide further evidence for the continuum model. The analysis of \mapu{nge} in non-initial positions shows that it consistently functions as a verb root (`to be') across contexts, while the ambiguity of \mapu{tuw} illustrates the gradient nature of the boundary between verb roots and suffix sequences. The directional compounding of \mapu{ru} demonstrates how verb roots combine with directional markers to form compounds, some of which have become lexicalised as adverbs or nouns.

\subsection{\label{sec.05.1} Position Correlates with Function}

The results presented in Section \ref{sec.04} suggest a correlation between position and function in the \mapu{Mapudüngun} verbal complex. This correlation can be summarised as follows:

\begin{table}[htbp]
\centering
\caption{Position-function correlation (selection)}
\label{tab:15}
\begin{tabular}{p{0.10\linewidth} p{0.32\linewidth} p{0.30\linewidth} }
\toprule
\textbf{Position} & \textbf{Primary function} & \textbf{Examples} \\
\midrule
V1 & Lexical modifier / independent verb & \mapu{müle, tripa, fem, kintu, ye, el, pe} \\
V2 & Head / applicative & \mapu{tu, pu, kantu, künu, fal} \\
V3/V4 & Aspectual / grammatical marker & \mapu{nge, tu, ye, rume} \\
\bottomrule
\multicolumn{3}{p{12cm}}{\footnotesize Note: In this table, V1 includes both independent verb usage and compound-initial usage. The examples are illustrative, not exhaustive.} \\
\end{tabular}
\end{table}

The diagnostic value of V1 position is suggested by the data: forms that appear in V1 — whether as independent verbs or as the first element of a compound — tend to retain lexical meaning and independence. Forms that are restricted to V2, V3, or V4 positions, and that do not occur independently, appear to have undergone grammaticalisation and function as bound suffixes.

This correlation is not categorical but gradient. Some forms appear in multiple positions, reflecting different degrees of grammaticalisation (see \hyperref[e4]{E.4}). For example, \mapu{tu} appears in V1 (13\% of occurrences; \hyperref[e4a]{E.4a} and \hyperref[e4b]{E.4b}), V2 (66\%; \hyperref[e4c]{E.4c}, \hyperref[e4d]{E.4d}, and \hyperref[e4e]{E.4e}), and V3 (20\%; e.g., \mapu{wenüykünutun} `to make amends', lit. `to leave somebody as friend again'). This distribution is consistent with the analysis of \mapu{tu} as a verb root that can function as a modifier, a head, or a grammatical marker depending on its position. In contrast, \mapu{fal} appears exclusively in non-initial positions: V2 (57\% of occurrences; \hyperref[e6b]{E.6b}), V3 (40\%; e.g., \mapu{katrütufal·lay} `inevitable, irrevocable', lit. `it mustn't be cut off'), and V4 (3\%). It never appears in V1. This distribution is consistent with its analysis as a bound suffix.

This study focuses on syntactic autonomy (positional distribution). Phonological autonomy tests (stress, phonological wordhood) are beyond the scope of this study, but would be necessary for a complete classification of these forms. For now, we treat positional distribution as a proxy for syntactic autonomy, following \citealp{zuniga2006} and \citealp{lehmann1995}.

\subsection{\label{sec.05.2} Grammaticalisation as a Continuum}

The positional data suggest a continuum from full verb to bound suffix, with forms occupying different points along the continuum. This continuum can be represented as follows:

\begin{figure}[htbp]
\centering
\begin{minipage}{0.9\linewidth}
\centering
\renewcommand{\arraystretch}{1.3}
\begin{tabular}{r c c c c c c c}
\multicolumn{8}{c}{\textbf{Full verb} $\xleftarrow{\hspace{3cm}}$ \textbf{Bound suffix}} \\[0.3cm]
\mapu{müle} & \mapu{fem} & \mapu{ye} & \mapu{ru} & \mapu{pu} & \mapu{künu} & \mapu{fal} & \\
\mapu{tripa} & \mapu{nü} & \mapu{el} & \mapu{meke} & \mapu{tu} & \mapu{kiaw}/\mapu{yaw} & \mapu{küle}/\mapu{le} & \\
\mapu{nge} & \mapu{kintu} & \mapu{pe} & \mapu{rume} & \mapu{kantu} & \mapu{ñma} & \mapu{ma} & \\
\mapu{elu} & \mapu{pi} & \mapu{entu}/\mapu{nentu} & & \mapu{tie} & \mapu{ül} & & \\
 & \mapu{kon} & & & & \mapu{lel} & & \\
\end{tabular}
\end{minipage}
\caption{\footnotesize Continuum from full verb to bound suffix based on positional distribution. Phonologically conditioned variants are grouped together (e.g., \mapu{kiaw}/\mapu{yaw}, \mapu{küle}/\mapu{le}, \mapu{entu}/\mapu{nentu}). The lexicalised form \mapu{rume} is placed in the flexible/balanced region, reflecting its intermediate status between verb root and bound suffix.}
\label{fig:02}
\end{figure}
\normalsize

The continuum reflects a process of grammaticalisation in which verb roots gradually lose independence, positional freedom, and lexical meaning, becoming bound suffixes. This process is not uniform: some forms have grammaticalised more than others, and the degree of grammaticalisation is reflected in their positional distribution. This pattern is consistent with the gradual nature of grammaticalisation described by \cite{hopper_traugott2003} and \cite{haspelmath2011a}. As \citeauthor{haspelmath2011a} (\citeyear{haspelmath2011a}: 342) observes, grammaticalisation involves ``the gradual coalescence into words,'' a process that is not categorical but gradual\footnote{The expression ``gradual coalescence into words'' refers to the process by which originally independent lexical items progressively fuse with adjacent material, losing their autonomy and becoming bound morphemes. Haspelmath uses the term to capture the cross-linguistic regularity of this process: forms do not shift from word to affix in a single step, but pass through intermediate stages (clitic, affixoid, etc.). The \mapu{Mapudüngun} continuum presented here provides a clear illustration of this gradual process.}. The \mapu{Mapudüngun} data provide a clear empirical illustration of this process: forms such as \mapu{müle} occupy the full-verb end of the continuum, while forms such as \mapu{fal} occupy the bound-suffix end, with a range of intermediate forms between them.

Several grammaticalisation paths can be identified:
\begin{enumerate}
    \item \textbf{Verb → suffix}: \mapu{müle} → \mapu{küle} / \mapu{le} (loss of V1 position, phonological reduction)
    \item \textbf{Verb → suffix}: \mapu{miaw} → \mapu{kiaw} / \mapu{yaw} (loss of V1 position, phonological reduction)
    \item \textbf{Verb → suffix}: \mapu{tüku} → \mapu{tüku} / \mapu{ntüku} (phonologically conditioned alternation)
    \item \textbf{Particle → suffix}: \mapu{ka} → \mapu{-ka-} (verbalisation and suffixation)
    \item \textbf{Demonstrative → suffix}: \mapu{fa} + \mapu{l} → \mapu{-fal-} (grammaticalisation of bound form)
\end{enumerate}

The data also suggest that grammaticalisation is not a single path but a set of parallel processes affecting different forms at different rates. This is consistent with the view that grammaticalisation is a gradual, non-uniform process (\citealp{hopper_traugott2003}; \citealp{lehmann1995}).

The path from verb to suffix is illustrated by \mapu{müle} `to be'. As an independent verb, \mapu{müle} appears in V1 (71 occurrences; \mapu{mülekey} `there is' in \hyperref[e6a]{E.6a}). Its reduced form \mapu{küle} appears as a stative form after consonants (e.g., \mapu{af-küle-y} `it is finishing'; see also \hyperref[e6b]{E.6b} and \hyperref[e9a]{E.9a}), and its further reduced form \mapu{le} appears after vowels (e.g., \mapu{amu-le-n} `I'm going'; see also \hyperref[e9b]{E.9b} and \hyperref[e13a]{E.13a}). This is consistent with the gradual loss of independence and phonological reduction that characterises grammaticalisation.

\subsection{\label{sec.05.3} The 36-Slot Template Revisited}

The findings of this study are consistent with a challenge to the 36-slot template proposed by \cite{smeets2008} as a grammatical reality. While the template has descriptive utility — it provides a convenient way to describe the order of suffixes in \mapu{Mapudüngun} verbal forms — the positional data suggest that it is a linearisation of a fundamentally different underlying structure.

A crucial distinction for understanding \mapu{Mapudüngun} verbal morphology is that between stem-level suffixation (non-fixed, derivational) and inflectional suffixation (fixed TAM, person, number). While inflectional suffixes occupy fixed positions and are uncontroversially suffixes, stem-level suffixes are better analysed as verb roots participating in radical concatenation. This study focuses on the latter, providing evidence that forms traditionally treated as stem-level suffixes may be verb roots whose function is determined by position in the compound.

Several observations support this conclusion:

\begin{enumerate}
    \item \textit{Positional flexibility}: Forms that \cite{smeets2008} analyses as suffixes (e.g., \mapu{tu} `to take', \mapu{ye} `to carry', \mapu{nge} `to be') appear in multiple positions (V1, V2, V3, V4), suggesting that they are not fixed to specific slots.
    \item \textit{Independent usage}: Forms that \cite{smeets2008} analyses as suffixes (e.g., \mapu{tu}, \mapu{ye}, \mapu{nge}) also appear as independent verbs, suggesting that they retain verb-like properties.
    \item \textit{Lexical meaning}: Forms that \cite{smeets2008} analyses as suffixes (e.g., \mapu{tu}, \mapu{ye}, \mapu{nge}) retain lexical meaning, suggesting that they are not fully grammaticalised.
    \item \textit{Continuum}: The positional data suggest a continuum from full verb to bound suffix, rather than a categorical distinction between roots and suffixes.
\end{enumerate}

For example, \mapu{tu} appears in V1 (13\% of occurrences; \hyperref[e4a]{E.4a} and \hyperref[e4b]{E.4b}), V2 (66\%; \hyperref[e4c]{E.4c}, \hyperref[e4d]{E.4d}, \hyperref[e4e]{E.4e}, and \hyperref[e12b]{E.12b}), and V3/V4 (21\%; \hyperref[e2a]{E.2a}, \hyperref[e2b]{E.2b}, and \hyperref[e8c]{E.8c}). This distribution is not easily captured by assigning \mapu{-tu-} to fixed slots (slots 36, 33, and 16 in \citealp{smeets2008}'s template), since the same form appears in multiple positions with different functions.

These observations suggest that the 36-slot template may be better understood as a descriptive heuristic than as a grammatical reality. The underlying grammar appears to be a recursive, category-neutral compounding system in which position determines function, and in which grammaticalisation is a gradual process.

The case studies of \mapu{nge} (\S\ref{sec.04.6}), \mapu{tuw} (\S\ref{sec.04.7}), and \mapu{ru} (\S\ref{sec.04.8}) illustrate the limitations of the slot-based approach. The variable behaviour of these forms — \mapu{nge} as a consistent verb root, \mapu{tuw} as an ambiguous form, \mapu{ru} as a root requiring directionals — is not easily captured by a fixed template that assigns each form to a single slot. These findings support the view that the template is a descriptive heuristic rather than a grammatical reality.

\subsection{\label{sec.05.4} Comparison with Zúñiga's Radical Concatenation}

The findings of this study are consistent with \cite{zuniga2006}'s model of radical concatenation. The data support the following claims:
\begin{itemize}
    \item Verb roots combine recursively to form complex predicates;
    \item Position within the compound correlates with function;
    \item The system is category-neutral (roots can be verbal, nominal, adjectival, or adverbial).
\end{itemize}

However, the present study also extends \cite{zuniga2006}'s model in several ways:

\begin{enumerate}
    \item \textbf{Quantitative refinement}: The positional data provide quantitative evidence for the distribution of roots across positions, refining \cite{zuniga2006}'s qualitative descriptions.
    \item \textbf{Extension to bound suffixes}: The data suggest that some forms have grammaticalised to the point where they no longer appear in V1, which is consistent with the existence of bound suffixes within the radical concatenation system.
    \item \textbf{Continuum model}: The data suggest a continuum from full verb to bound suffix, indicating that the distinction between compounding and suffixation is a matter of degree rather than category.
\end{enumerate}

\paragraph{\example{14} \label{e14}}~
\vspace{-10pt}
\begin{enumerate}[label=\alph*.]
\item \label{e14a} \mapuex{ kon \hspace{12pt} -tu \hspace{12pt} -n} \hfill (Corpus data) \\
      \gloss{enter +take +INF} \\
      `to pop in [to see someone]'
\item \label{e14b} \mapuex{ trana \hspace{1pt} -kon \hspace{10pt} -i} \hfill (\citealp{deaugusta1934}) \\
      \gloss{fall +enter +3} \\
      `it fell in(side)'
\item \label{e14c} \mapuex{ af \hspace{8pt} -el \hspace{18pt} -uw \hspace{6pt} -kon \hspace{12pt} -ün} \hfill (de Augusta in \citealp{chandia2014}) \\
      \gloss{end +leave +REF +enter +INF} \\
      `to get bored of something'; lit.: `to leave oneself entered at the end'
\end{enumerate}
\normalsize

For instance, \cite{zuniga2006} lists \mapu{kon} as a V1 root (`to enter'), but our data show that \mapu{kon} appears in V1 (80\%; \hyperref[e14a]{E.14a}), V2 (24\%; \hyperref[e14b]{E.14b}), and V3 (2\%; \hyperref[e14c]{E.14c}). This distribution is more flexible than a simple V1 classification would suggest. (The Chilean expression \textit{algo es como para entrar a aburrirse} `it's enough to start getting bored with' captures the nuance of the V3 construction in \hyperref[e14c]{E.14c}.)

These refinements do not contradict \cite{zuniga2006}'s model but rather extend it to account for the full range of forms in the \mapu{Mapudüngun} verbal complex.

\cite{baker1988}'s theory of incorporation provides a broader typological context for these findings. In his framework, incorporation is a syntactic process in which a lexical root moves into a verbal head, creating a complex predicate. This is similar to the structure observed in \mapu{Mapudüngun} radical concatenation, where verb roots combine recursively to form complex predicates. The \mapu{Mapudüngun} data are therefore consistent with \cite{baker1988}'s model while also extending it to include verb-verb compounding alongside noun incorporation.

\subsection{\label{sec.05.5} Theoretical Implications}

The findings of this study have implications for several interconnected areas: the typology of polysynthetic languages, the analysis of compounding vs. suffixation, grammaticalisation theory, and the design of morphological analysers. At their core, these implications converge on a single insight: the distinction between compounding and suffixation is not categorical but gradient, and the \mapu{Mapudüngun} data provide a clear empirical illustration of this continuum.

\textbf{For polysynthetic morphology}: The \mapu{Mapudüngun} data suggest that polysynthetic languages may not have a categorical distinction between compounding and suffixation. Instead, the two processes may form a continuum, with forms moving from compounding to suffixation through grammaticalisation. This is consistent with \cite{baker1988}'s observation that incorporation and suffixation are not always clearly distinguishable. In his model, the distinction depends on whether the incorporated element retains lexical independence or has become semantically bleached. The \mapu{Mapudüngun} data suggest that this distinction is gradient: forms like \mapu{tu} `to take', \mapu{ye} `to carry', and \mapu{nge} `to be' retain lexical meaning even in non-initial positions, while forms like \mapu{fal} and \mapu{küle} have undergone fuller grammaticalisation. This challenges traditional typological approaches that treat compounding and suffixation as discrete categories, and has implications for how we model polysynthetic languages.

\textbf{For compounding vs. suffixation}: The same gradient view is supported by \citeauthor{haspelmath2023} (\citeyear{haspelmath2023}, \citeyear{haspelmath2024}) on the definition of ``word'' and the distinction between inflection and derivation. \citeauthor{haspelmath2024} argues that inflection and derivation are not discrete categories but traditional comparative concepts that apply to varying degrees across languages. Similarly, the \mapu{Mapudüngun} data suggest that compounding and suffixation are not discrete categories but points on a continuum, with forms such as \mapu{tu} and \mapu{ye} occupying an intermediate position between full verbs and bound suffixes.

Forms like \mapu{tu} (\hyperref[e4]{E.4}) and \mapu{ye} (\hyperref[e8]{E.8} and \hyperref[e15]{E.15}) illustrate this gradient nature. They retain lexical meaning (`to take', `to carry') and appear in V1 independently (\mapu{tu} \hyperref[e4a]{E.4a} and \hyperref[e4b]{E.4b}; \mapu{ye} \hyperref[e15a]{E.15a}), but they also appear in V2 as applicative heads (\mapu{tu} \hyperref[e4c]{E.4c}, \hyperref[e4d]{E.4d}, \hyperref[e4e]{E.4e}, \hyperref[e12b]{E.12b}, and \hyperref[e14a]{E.14a}; \mapu{ye} \hyperref[e8a]{E.8a}, \hyperref[e8b]{E.8b}, and \hyperref[e8c]{E.8c}) and in V3 as grammatical markers (\mapu{tu} \hyperref[e2a]{E.2a}, \hyperref[e2b]{E.2b}, and \hyperref[e8c]{E.8c}; \mapu{ye} \hyperref[e15b]{E.15b}). They are neither full verbs nor bound suffixes, but appear to occupy an intermediate position on the continuum.

\paragraph{\example{15} \label{e15}}~
\vspace{-10pt}
\begin{enumerate}[label=\alph*.]
\item \label{e15a} \mapuex{ ye \hspace{16pt} -y } \hfill (Corpus data) \\
      \gloss{carry +3} \\
      `it carries'
\item \label{e15b} \mapuex{ amu -l \hspace{8pt} -ni \hspace{15pt} -ye \hspace{18pt} -el } \hfill (\citealp{minjusticia2009}) \\
      \gloss{go +CA +have +carry +OVN} \\
      `he is represented by'; lit.: `to make go [someone] to have [him] carried'
\end{enumerate}
\normalsize

\textbf{For grammaticalisation theory}: The \mapu{Mapudüngun} data provide a clear case study of grammaticalisation in a polysynthetic language. The continuum from full verb to bound suffix is consistent with the gradual loss of independence, positional freedom, and lexical meaning that characterizes grammaticalisation (cf. \citealp{hopper_traugott2003}; \citealp{lehmann1995}).

Unlike many well-studied cases of grammaticalisation, where the process is largely historical and the intermediate stages are no longer productive, \mapu{Mapudüngun} shows a synchronically observable continuum, with forms at different stages of grammaticalisation coexisting in the modern language. This makes it a particularly valuable case for understanding the mechanisms and pathways of grammaticalisation.

\textbf{For morphological analysis}: The analysis presented here has a methodological consequence for the design of morphological analysers. The first analyser developed for \mapu{Mapudüngun}, \textsc{agma} (A Grammar of Mapuche Analyser), was built entirely on \cite{smeets2008}'s grammar, implementing the 36-slot template as a computational model. However, applying this model to the corpus revealed recurrent problems: the same forms were assigned to different slots depending on their function, and the proliferation of homophonous suffixes obscured their underlying identity. These problems motivated the research presented in this article.

The second analyser, \textsc{düngupeyüm}, was designed in response to these findings. It adopts a \textbf{lexical-based tagging approach}: forms are tagged by their lexical meaning (e.g., \mapu{müle} as `be', \mapu{miaw} as `wander', \mapu{tüku} as `put', \mapu{entu} as `take out'), not by their surface form or by the function they perform in a specific construction. This contrasts with the function-based tagging implicit in the slot-based model, where the same form is assigned different labels (verbaliser, transitiviser, repetitive) depending on the slot it occupies.

However, this lexical-based approach cannot be applied uniformly. Some forms have undergone functional specialisation beyond a simple verb-root analysis: the stative form \mapu{küle}/\mapu{le}, for instance, has a specialised stative function that is not simply reducible to \mapu{müle} `to be'. Other forms present analytical challenges in specific contexts:
\begin{itemize}
    \item \mapu{tu} has many functions (applicative, repetitive, transitiviser) that are not always clearly reducible to `take';
    \item \mapu{ye} + \mapu{-m} is interpreted as `former, deceased' in some contexts, a function that may be related to `carry' but requires further research to confirm;
    \item \mapu{nge} appears as an imperative 2SG marker, homophonous with the copular verb `to be';
    \item \mapu{tuw} is ambiguous between a verb root (`to begin, originate') and the sequence \mapu{tu} + \mapu{w} (reflexive/reciprocal).
\end{itemize}

These forms require further research before a definitive analysis can be offered. The lexical-based tagging approach is therefore best understood as a \textbf{working hypothesis}: it is adopted where the evidence supports it, and it is revised where further research shows that a form has grammaticalised beyond a simple verb-root analysis. This is consistent with the continuum model proposed here: forms occupy different points on the continuum from full verb to bound suffix, and their treatment in the analyser should reflect this gradient rather than imposing a uniform category on all of them.

This shift from a grammar-based analyser (\textsc{agma}) to a research-based analyser (\textsc{düngupeyüm}) illustrates how theoretical advances can inform computational tools, and vice versa: the analyser served both as a practical instrument and as a diagnostic for the theory. The methodological implications of this shift — particularly the treatment of ambiguous forms — are discussed further in the context of the present study's limitations and future research directions (§\ref{sec.05.6}).

\subsection{\label{sec.05.6} Limitations and Future Research}

Several limitations of this study should be acknowledged, and directions for future research are suggested.

\textbf{Limitations:}
\begin{enumerate}
    \item \textbf{Corpus composition}: The corpus is not balanced across periods, and the Contemporary period is substantially overrepresented (see §\ref{sec.03.1}, Tables \ref{tab:03} and \ref{tab:04}). As noted in §\ref{sec.03.5.1}, this imbalance is not only a limitation but also a descriptive observation about the changing ecology of written \mapu{Mapudüngun}. It may, however, affect the generalisability of the findings to earlier periods.
    \item \textbf{Genre variation}: The corpus includes both naturalistic texts and metalinguistic materials, which may have influenced the results despite the cleaning and verification procedures.
    \item \textbf{Sampling}: The sample of up to 60 lines per form may not capture rare or marginal occurrences. Additionally, some forms yielded fewer than 60 valid lines (see Table \ref{tab:07}).
    \item \textbf{Lexicon coverage}: The lexicon used for segmentation is not exhaustive; some roots may have been missed, and some false positives may have been included (see §\ref{sec.03.3}).
    \item \textbf{Single-annotator verification}: Manual verification was conducted by a single annotator (the author). No inter-annotator agreement testing was possible, and the results are therefore subject to individual judgment (see §\ref{sec.03.4}).
    \item \textbf{Phonological autonomy}: This study has focused on syntactic autonomy (positional distribution). Phonological tests (stress, phonological wordhood) were beyond the scope of the study, but would be necessary for a complete classification of these forms (see §\ref{sec.05.1}).
    \item \textbf{Ambiguous forms}: Some forms could not be definitively classified within the present study (e.g., \mapu{tuw} as verb root or \mapu{tu} + \mapu{w}; \mapu{nge} as imperative 2SG; \mapu{ye} + \mapu{-m} as `former, deceased'). These require further research (see §\ref{sec.05.5}).
\end{enumerate}

\textbf{Future research:}
\begin{enumerate}
    \item \textbf{Period analysis}: A diachronic analysis of positional distribution across periods would reveal whether forms are undergoing grammaticalisation over time. Such diachronic analysis would benefit from \cite{haspelmath2011b}'s framework for understanding the indeterminacy of word segmentation across time. As \cite{haspelmath2011b} argues, the boundaries between roots, clitics, and affixes often shift over time, making historical corpora particularly valuable for tracking grammaticalisation processes.
    \item \textbf{Productivity tests}: Testing which combinations are productive vs. lexicalised would provide further evidence for the radical concatenation model.
    \item \textbf{Historical reconstruction}: Tracing the development of bound suffixes from verb roots would illuminate the historical processes underlying the continuum.
    \item \textbf{Comparative studies}: Comparing \mapu{Mapudüngun} with other polysynthetic languages would test the generalisability of the continuum model.
    \item \textbf{Phonological tests}: Applying phonological autonomy tests (stress, phonological wordhood) to the forms analysed here would provide a more complete classification and help resolve ambiguous cases (e.g., \mapu{tuw}).
    \item \textbf{Inter-annotator agreement}: Future work with multiple trained annotators would strengthen the reliability of the manual verification and allow inter-annotator agreement to be measured.
    \item \textbf{Resolving ambiguous forms}: Further research is needed on the forms identified in §\ref{sec.05.5} as requiring additional analysis: \mapu{tu} (many functions), \mapu{ye} + \mapu{-m} (`former, deceased'), \mapu{nge} (imperative 2SG), and \mapu{tuw} (verb root vs. \mapu{tu} + \mapu{w}).
\end{enumerate}

\section{\label{sec.06} Conclusion}

This study set out to test the hypothesis that forms traditionally analysed as suffixes in \mapu{Mapudüngun} verbal morphology may be better understood as verb roots participating in radical concatenation \citep{zuniga2006}. Through a corpus-based analysis of the positional distribution of 30 target forms, we have provided evidence that is consistent with a challenge to the 36-slot template proposed by \citeauthor{smeets2008} (\citeyear{smeets2008}), and that supports a model in which position determines function within a recursive, category-neutral compounding system.

The results suggest a continuum from full verb to bound suffix. Towards one end of the continuum, forms such as \mapu{müle}, \mapu{tripa}, \mapu{nge}, and \mapu{elu} appear predominantly in V1 position with high independent usage, which is consistent with their status as full verbs. Towards the other end, forms such as \mapu{fal}, \mapu{küle}, \mapu{le}, \mapu{kiaw}, \mapu{yaw}, and \mapu{ñma} are restricted to non-initial positions and do not occur independently, which is consistent with their status as bound suffixes. Between these extremes, a range of forms — including \mapu{tu}, \mapu{ye}, \mapu{rume}, and \mapu{ka} — show varying degrees of independence and positional flexibility, illustrating the gradient nature of the distinction between compounding and suffixation.

The case studies presented in §\ref{sec.04.6}–§\ref{sec.04.8} provide further empirical support for this continuum model. The analysis of \mapu{nge} in non-initial positions illustrates the core argument of this study. In forms like \mapu{küme-nge-y} `it is good', \mapu{nge} functions as a verb root (`to be') combining with an adjective root in a compound. Its analysis as a passive suffix or verbaliser is not supported by the data, which indicate that \mapu{nge} consistently contributes the lexical meaning `to be' across all contexts — whether it combines with transitive verbs (where a passive reading may arise), intransitive verbs (where passive is impossible), or non-verbal roots such as adjectives, nouns, and demonstratives.

The findings have several theoretical implications. First, they are consistent with a challenge to the 36-slot template as a grammatical reality, suggesting instead that it is better understood as a descriptive heuristic — a linearisation of a fundamentally recursive compounding system. Second, they support and extend \cite{zuniga2006}'s radical concatenation model by providing quantitative evidence for positional distribution and by identifying a continuum of grammaticalisation from full verb to bound suffix. Third, they align with broader theoretical frameworks on grammaticalisation (\citealp{hopper_traugott2003}; \citealp{lehmann1995}) and incorporation \citep{baker1988}, and with recent work on the gradient nature of morphological categories (\citealp{haspelmath2011a}, \citeyear{haspelmath2011b}; \citeyear{haspelmath2023}, \citeyear{haspelmath2024}, \citeyear{haspelmath2025}).

The methodological contribution of this study has implications beyond the \mapu{Mapudüngun} case. The analyser \textsc{düngupeyüm} adopts a \textbf{lexical-based tagging approach}, in which forms are tagged by their lexical meaning rather than by the function they perform in a specific construction. This approach is consistent with the radical concatenation model and contrasts with the function-based tagging implicit in the slot-based model. However, it is applied with caution: forms such as \mapu{tu}, \mapu{ye}, \mapu{nge}, and \mapu{tuw} present contexts in which a simple verb-root analysis may not be sufficient, and these require further research. The lexical-based tagging approach is therefore offered as a working hypothesis, to be refined as our understanding of these forms advances. The shift from a grammar-based analyser (\textsc{agma}) to a research-based analyser (\textsc{düngupeyüm}) illustrates how theoretical advances can inform computational tools, and vice versa.

Several limitations of this study should be acknowledged. The corpus is not balanced across periods, and the Contemporary period is overrepresented. The manual verification sample of up to 60 lines per form, while sufficient for detecting major patterns, may not capture rare or marginal occurrences. Additionally, manual verification was conducted by a single annotator, and no inter-annotator agreement testing was possible. Most importantly, this study has focused on syntactic autonomy (positional distribution); phonological autonomy tests (stress, phonological wordhood) would be necessary for a complete classification of these forms. These limitations point to directions for future research, including diachronic analysis across periods, productivity tests, historical reconstruction, and comparative studies with other polysynthetic languages.

In conclusion, the positional distribution data presented in this study provide evidence that is consistent with the radical concatenation model of \mapu{Mapudüngun} verbal morphology. The distinction between compounding and suffixation is not categorical but gradient, with forms occupying different points along a continuum of grammaticalisation. The 36-slot template, while descriptively useful, does not appear to capture the recursive, position-dependent nature of the \mapu{Mapudüngun} verbal complex. The underlying grammar appears to be a system in which verb roots — and occasionally nouns, adjectives, and adverbs — combine recursively to form complex predicates, with position determining function and degree of grammaticalisation. This study thus contributes to a deeper understanding of \mapu{Mapudüngun} morphology and to broader debates on the nature of compounding, suffixation, and grammaticalisation in polysynthetic languages.

\newpage
\bibliographystyle{johd}
\bibliography{bib}

\newpage
\section{\label{sec.07} Appendices}

\subsection{\label{sec.07.1} Appendix A: Tag Glossary}

The following tags are used in the interlinear glosses throughout this article.
\begin{multicols}{2}
\setlength{\columnseprule}{0.1pt}
\raggedright
\noindent
\textsc{1} \hfill 1\textsuperscript{st} Person \\
\textsc{2} \hfill 2\textsuperscript{nd} Person \\
\textsc{3} \hfill 3\textsuperscript{rd} Person \\
\textsc{3p} \hfill 3\textsuperscript{rd} Person Patient \\
\textsc{adj} \hfill Adjectiviser \\
\textsc{adv} \hfill Adverbialiser \\
\textsc{and} \hfill Andative \\
\textsc{apl} \hfill Applicative \\
\textsc{ben} \hfill Benefactive \\
\textsc{ca} \hfill Causative \\
\textsc{cf} \hfill Constant Feature \\
\textsc{dl} \hfill Dual \\
\textsc{edo} \hfill External Direct Object \\
\textsc{evd} \hfill Evidential \\
\textsc{exp} \hfill Experiencer \\
\textsc{fac} \hfill Factitive \\
\textsc{fut} \hfill Future \\
\textsc{hab} \hfill Habituative \\
\textsc{imp} \hfill Imperative \\
\textsc{ind} \hfill Indicative \\
\textsc{ind.1sg} \hfill Indicative 1\textsuperscript{st} Person Singular \\
\textsc{inf} \hfill Infinitive \\
\textsc{inv} \hfill Inverse \\
\textsc{io} \hfill Indirect Object \\
\textsc{ipd} \hfill Impeditive \\
\textsc{ivn} \hfill Instrumental Verbal Noun \\
\textsc{loc} \hfill Locative \\
\textsc{mio} \hfill More Involved Object \\
\textsc{neg} \hfill Negation \\
\textsc{ovn} \hfill Object Verbal Noun \\
\textsc{pl} \hfill Plural \\
\textsc{pr} \hfill Progressive \\
\textsc{prps} \hfill Progressive Persistent \\
\textsc{px} \hfill Proximity \\
\textsc{re} \hfill Repetitive/Restorative \\
\textsc{ref} \hfill Reflexive/Reciprocal \\
\textsc{ri} \hfill Ruptured Implicature \\
\textsc{sbj} \hfill Subjunctive \\
\textsc{sg} \hfill Singular \\
\textsc{st} \hfill Stative \\
\textsc{sud} \hfill Suddenness \\
\textsc{svn} \hfill Subject Verbal Noun \\
\textsc{tr} \hfill Transitiviser \\
\textsc{ven} \hfill Venitive \\
\textsc{verb} \hfill Verbaliser \\
\end{multicols}

\noindent
\textit{Note:} In the glosses, morpheme boundaries are indicated by the \texttt{+} symbol. The abbreviation \textsc{tam} (Tense-Aspect-Mood) is used in the text but not in the interlinear glosses.

\subsection{\label{sec.07.2} Appendix B: The 30 Target Forms and Their Meanings}

The following table lists the 30 target forms analysed in this study, with their meanings and proposed status.

\begin{longtable}{@{} p{1.5cm} p{4cm} p{2.5cm} p{6cm} @{}}
\caption{The 30 target forms, with meanings and proposed status}
\label{tab:target-forms} \\
\toprule
\textbf{Form} & \textbf{Meaning} & \textbf{Status} & \textbf{Notes} \\
\midrule
\endfirsthead
\caption[]{The 30 target forms (continued)} \\
\toprule
\textbf{Form} & \textbf{Meaning} & \textbf{Status} & \textbf{Notes} \\
\midrule
\endhead
\bottomrule
\endfoot
\mapu{müle} & to be (locative) & Full verb & V1-dominant, independent \\
\mapu{nie} & to have & Full verb & V1-dominant, independent \\
\mapu{nge} & to be (copular) & Full verb & Also passive/verbaliser \\
\mapu{miaw} & to wander, to roam & Full verb & Source of \mapu{kiaw}/\mapu{yaw} \\
\mapu{tüku} & to put, to place & Full verb & Also \mapu{ntüku} \\
\mapu{entu} & to take out, to remove & Full verb & Also \mapu{nentu} \\
\mapu{meke} & to be busy, to do & Full verb & Also progressive \\
\mapu{tu} & to take, to grab & Verb root & Many functions (applicative, repetitive) \\
\mapu{ye} & to carry & Verb root & Also oblique marker \\
\mapu{pe} & to see, to find & Verb root & Also proximity marker \\
\mapu{ru} & to pass, to go through & Verb root & Requires directionals \\
\mapu{pu} & to arrive & Verb root & Also locative marker \\
\mapu{fem} & to do thus / like that & Verb root & Also immediate action \\
\mapu{nü} & to take, to grab & Verb root & \\
\mapu{kintu} & to look for, to search & Verb root & From \mapu{kin} + \mapu{tu} \\
\mapu{tuw} & to begin, to originate & Ambiguous & Also \mapu{tu} + \mapu{w} \\
\mapu{pi} & to say & Verb root & \\
\mapu{kon} & to enter, to begin & Verb root & \\
\mapu{el} & to leave, to put & Verb root & Also benefactive \\
\mapu{elu} & to give & Full verb & \\
\mapu{nentu} & to take out (variant) & Verb root & Variant of \mapu{entu} \\
\mapu{rume} & very, even; suddenness & Lexicalised & From \mapu{ru} + \mapu{me} \\
\mapu{tie} & to persist, to insist & Verb root & Variant of \mapu{kute} \\
\mapu{kantu} & to play, to joke & Verb root & \\
\mapu{künu} & to leave (in a state) & Bound suffix & Perfect persistent \\
\mapu{ül} & to apply to, to direct at & Bound suffix & Causative/MIO \\
\mapu{fal} & must, should & Bound suffix & Debitive \\
\mapu{lel} & to leave for someone & Bound suffix & Benefactive variant \\
\mapu{küle} & to be (stative) & Bound suffix & From \mapu{müle} \\
\mapu{le} & to be (stative, reduced) & Bound suffix & From \mapu{müle} \\
\mapu{kiaw} & ambulative & Bound suffix & From \mapu{miaw} \\
\mapu{yaw} & ambulative (variant) & Bound suffix & From \mapu{miaw} \\
\mapu{ñma} & experiencer & Bound suffix & Also \mapu{ma} \\
\mapu{ma} & experiencer (variant) & Bound suffix & Variant of \mapu{ñma} \\
\mapu{ka} & and, also, other & Particle/suffix & Continuative; independent as conjunction \\
\bottomrule
\multicolumn{4}{p{14cm}}{\footnotesize Note: ``Status'' indicates the proposed classification based on the analysis presented in this article: \textit{full verb} (V1-dominant with high independent usage), \textit{verb root} (V1-dominant with significant independent usage), \textit{bound suffix} (no independent usage, restricted to non-initial positions), \textit{lexicalised} (frozen compound functioning as a separate lexical item), \textit{ambiguous} (status unresolved), \textit{particle/suffix} (functions as both).} \\
\end{longtable}

\subsection{\label{sec.07.3} Appendix C: Manual Verification Data by Period}

Table \ref{tab:verification-period} presents the complete manual verification data by period. The period distribution of the sampled lines reflects the composition of the corpus (see §\ref{sec.03.1}) rather than any deliberate sampling strategy.

\begin{longtable}{@{} p{1.4cm} p{1.4cm} p{1.4cm} p{1.4cm} p{1.4cm} p{1.4cm} p{1.4cm} @{}}
\caption{Manual verification: complete data by period}
\label{tab:verification-period} \\
\toprule
\textbf{Form} & \textbf{Occ.} & \textbf{Forms} & \textbf{Lines} & \textbf{Early} & \textbf{Trans.} & \textbf{Contemp.} \\
\midrule
\endfirsthead
\caption[]{Manual verification: complete data by period (continued)} \\
\toprule
\textbf{Form} & \textbf{Occ.} & \textbf{Forms} & \textbf{Lines} & \textbf{Early} & \textbf{Trans.} & \textbf{Contemp.} \\
\midrule
\endhead
\bottomrule
\endfoot
\mapu{müle} & 81 & 55 & 60 & 2 & 8 & 50 \\
\mapu{le} & 33 & 32 & 32 & 4 & 5 & 23 \\
\mapu{küle} & 50 & 48 & 48 & 2 & 6 & 40 \\
\mapu{ka} & 42 & 36 & 26 & 4 & 7 & 15 \\
\mapu{fem} & 73 & 35 & 58 & 6 & 5 & 47 \\
\mapu{fal} & 32 & 30 & 27 & 7 & 12 & 8 \\
\mapu{tu} & 79 & 72 & 49 & 4 & 9 & 36 \\
\mapu{ye} & 60 & 50 & 44 & 2 & 17 & 25 \\
\mapu{rume} & 64 & 51 & 57 & 9 & 9 & 39 \\
\mapu{nge} & 117 & 95 & 60 & 7 & 14 & 39 \\
\mapu{miaw} & 79 & 44 & 60 & 5 & 12 & 43 \\
\mapu{kiaw} & 75 & 58 & 56 & 6 & 35 & 15 \\
\mapu{yaw} & 57 & 50 & 49 & 3 & 7 & 39 \\
\mapu{kantu} & 62 & 49 & 55 & 2 & 17 & 36 \\
\mapu{kintu} & 71 & 55 & 59 & 8 & 23 & 28 \\
\mapu{tuw} & 74 & 52 & 59 & 4 & 15 & 40 \\
\mapu{nü} & 51 & 39 & 44 & 5 & 19 & 20 \\
\mapu{pe} & 47 & 40 & 37 & 5 & 15 & 16 \\
\mapu{pi} & 74 & 55 & 52 & 7 & 13 & 32 \\
\mapu{ru} & 15 & 15 & 13 & 2 & 1 & 10 \\
\mapu{tripa} & 91 & 48 & 37 & 2 & 12 & 23 \\
\mapu{pu} & 43 & 39 & 31 & 4 & 13 & 14 \\
\mapu{el} & 43 & 38 & 30 & 5 & 12 & 13 \\
\mapu{ül} & 47 & 43 & 41 & 6 & 11 & 24 \\
\mapu{lel} & 45 & 40 & 43 & 3 & 9 & 31 \\
\mapu{elu} & 69 & 58 & 53 & 4 & 6 & 43 \\
\mapu{ñma} & 63 & 58 & 55 & 0 & 23 & 32 \\
\mapu{ma} & 11 & 10 & 9 & 3 & 4 & 2 \\
\mapu{entu} & 79 & 60 & 60 & 6 & 7 & 47 \\
\mapu{nentu} & 82 & 68 & 59 & 9 & 16 & 34 \\
\mapu{tüku} & 77 & 65 & 56 & 13 & 42 & 1 \\
\mapu{ntüku} & 74 & 59 & 60 & 11 & 45 & 4 \\
\mapu{kon} & 45 & 37 & 40 & 5 & 14 & 21 \\
\mapu{künu} & 67 & 63 & 60 & 0 & 22 & 38 \\
\mapu{tie} & 7 & 5 & 7 & 2 & 0 & 5 \\
\mapu{meke} & 64 & 64 & 60 & 1 & 9 & 50 \\
\mapu{nie} & 82 & 57 & 61 & 2 & 11 & 48 \\

\bottomrule
\multicolumn{7}{p{11cm}}{\footnotesize Note: ``Occ.'' = occurrences (individual instances of the searched form in the valid lines); ``Forms'' = distinct sub-forms (types) containing the searched form; ``Lines'' = valid lines (out of 60 extracted); ``Early'' = Early Contact; ``Trans.'' = Transition; ``Contemp.'' = Contemporary. The period distribution reflects the corpus composition (see §\ref{sec.03.1}).} \\
\end{longtable}

\subsection{\label{sec.07.4} Appendix D: Corpus Sources by Period}

The following sources constitute the corpus analysed in this study. All texts are published materials compiled by the author or accessed through the CORLEXIM database (\citealp{chandia2014}). Sources are listed chronologically within each period.

\subsubsection{\label{sec.07.4.1} Early Contact Period (1606–1846)}

\begin{itemize}
    \item de Valdivia (1606). \textit{Vocabulario de la lengua de Chile}. Lima. [Dictionary; accessed through CORLEXIM]
    \item de Valdivia (1684). \textit{Arte y gramatica general de la lengua que corre en todo el Reyno de Chile}. Seville. [Grammar]
    \item Febrés (1765). \textit{Arte de la lengua general del Reyno de Chile}. Lima. [Grammar]
    \item Febrés (1765b). \textit{Vocabulario hispano-chileno}. Lima. [Dictionary; accessed through CORLEXIM]
    \item Febrés (1846). \textit{Gramática de la lengua chilena}. Santiago. [Grammar]
    \item Febrés (1846b). \textit{Diccionario chileno-hispano}. Santiago. [Dictionary; accessed through CORLEXIM]
    \item Febrés (1882). \textit{Diccionario araucano-español, o sea calepino chileno-hispano}. Santiago. [Dictionary; accessed through CORLEXIM]
    \item Febrés (1884). \textit{Gramática araucana, ó sea arte de la lengua general de los indios de Chile}. Buenos Aires. [Grammar]
\end{itemize}

\subsubsection{\label{sec.07.4.2} Transition Period (1916–1930)}

\begin{itemize}
    \item de Augusta and de Fraunhäusl (1910). \textit{Lecturas araucanas}. Valdivia. [Narrative texts]
    \item Guevara (1913). \textit{Las últimas familias i costumbres araucanas}. Santiago. [Ethnographic text with native narratives]
    \item de Augusta (1916). \textit{Diccionario araucano-español y español-araucano}. Santiago. [Dictionary; accessed through CORLEXIM]
    \item Wilhelm et al. (1930). \textit{Vida y costumbres de los indígenas araucanos en la segunda mitad del siglo XIX}. Santiago. [Autobiography of \mapu{Paskwal Koña}]
    \item de Augusta and de Fraunhäusl (1934). \textit{Lecturas araucanas}. Padre Las Casas. [Narrative texts]
\end{itemize}

\subsubsection{\label{sec.07.4.3} Contemporary Period (1992–present)}

The Contemporary period is too extensive to list in full here. The corpus comprises over 288 texts, including grammars and linguistic descriptions (\citeauthor{salas1992b}, \citeauthor{zuniga2006}, \citeauthor{smeets2008}), native-authored literature, institutional translations and documents, and digital resources. A complete list is available in the supplementary materials.

Representative sources include:

\begin{itemize}
    \item Salas (1992). `Antología del cuento mapuche' (pp. 209–338), in \textit{El mapuche o araucano}. Madrid: Mapfre.
    \item Zúñiga (2006). `Textos en mapudungun' (pp. 265–288), in \textit{Mapudungun: El habla mapuche}. Santiago: Centro de Estudios Públicos.
    \item Smeets (2008). `Texts' (pp. 369–487), in \textit{A Grammar of Mapuche}. Berlin: Mouton de Gruyter.
    \item CONADI (1994–1996). \textit{Diarios Nº 1–4}. Temuco: CONADI.
    \item Biblioteca del Congreso Nacional de Chile (BCN) (2006–2023). Various institutional translations.
    \item Oficina Internacional del Trabajo (OIT) (2006). \textit{Pataka kayumari aylla chilka pu mapuche ngeal...}. Santiago: OIT.
    \item Fundación Pehuen (2000a–c). \textit{Mawida: epew ngutram}. Santiago: Pehuén.
    \item Wirimilla (2001, 2005a, 2005b). Various works. Santiago: Ñuke Mapuförlaget.
\end{itemize}

A more detailed list of all 358 texts in the full corpus and 308 texts in the monolingual corpus is provided in \citealp{chandia2026c}: §7.2.

\end{document}